\documentclass[10pt,twocolumn,letterpaper]{article}

\usepackage[pagenumbers]{cvpr} 

\usepackage{cuted} %

\usepackage{currfile} %

\usepackage{caption} %

\usepackage{bm}
\usepackage[breakable,skins,most]{tcolorbox}
\usepackage{calc}
\usepackage{multirow}
\usepackage{pifont}
\usepackage{colortbl}
\usepackage[T1,OT1]{fontenc}  %
\usepackage{tikz}
\usepackage{pdfrender}
\usepackage{nicematrix}
\usepackage{relsize}
\usepackage{xparse}
\usepackage{titletoc}
\usepackage{amsthm}  %
\usepackage[euler]{textgreek}  %

\usetikzlibrary{patterns}

\definecolor{goodgreen}{rgb}{0.0, 0.56, 0.0}
\definecolor{badgray}{HTML}{666666}
\definecolor{oursrow}{rgb}{0.98, 0.94, 1.0}
\definecolor{ourpurple}{RGB}{225, 213, 231}
\definecolor{attcol}{HTML}{0072B2}  %
\definecolor{deccol}{HTML}{D55E00}  %
\definecolor{clscol}{HTML}{009E73}  %

\newcommand{\method}{W\textepsilon{}Fix\xspace}
\newcommand{\methodfull}{\textbf{W}hat, \textbf{W}here, \textbf{W}hy? \textbf{Fix}!\xspace}
\newcommand{\methodplus}{\method{}+\xspace}

\newcommand{\supref}[1]{Supp.~\ref{#1}}

\DeclareMathOperator*{\argmax}{arg\,max}
\DeclareMathOperator{\unit}{unit}

\DeclareMathOperator{\cosim}{cosim}
\DeclareMathOperator{\rank}{rank}

\newcommand{\vect}[1]{\bm{#1}}
\newcommand{\matr}[1]{\mathbf{#1}}

\newcommand{\classdir}{\vect{d}_{\mathrm{cls}}}
\newcommand{\contextdir}{\vect{d}_{\mathrm{ctx}}}
\newcommand{\attrdir}{\vect{d}_{\mathrm{attr}}}
\newcommand{\spurdir}{\vect{d}_{\mathrm{spur}}}
\newcommand{\spurdirimg}{\spurdir^{\mathrm{img}}}
\newcommand{\classdirimg}{\classdir^{\mathrm{img}}}
\newcommand{\attreffect}{\vect{\delta}}
\newcommand{\textproto}{\vect{t}}
\newcommand{\groupmean}{\vect{\mu}}
\newcommand{\refmean}{\vect{\mu}_{\mathrm{ref}}}

\newcommand{\classlabels}{\mathcal{Y}}
\newcommand{\finelabels}{\classlabels_{\mathrm{fine}}}
\newcommand{\wordvocab}{\mathcal{V}}
\newcommand{\descset}{\mathcal{D}}
\newcommand{\maskeddescset}{\tilde{\descset}}
\newcommand{\attrwords}{\mathcal{W}}
\newcommand{\posattrwords}{\attrwords^+}
\newcommand{\negattrwords}{\attrwords^-}
\newcommand{\attratoms}{\mathcal{A}}
\newcommand{\classatoms}{\mathcal{T}}

\newcommand{\imgenc}{f_{\mathrm{V}}}
\newcommand{\editedimgenc}{\tilde{f}_{\mathrm{V}}}
\newcommand{\txtenc}{f_{\mathrm{T}}}
\newcommand{\auxenc}{f_{\mathrm{T}'}}
\newcommand{\llmgen}{\Phi_{\mathrm{LLM}}}

\newcommand{\descprompt}{p_{\mathrm{desc}}}
\newcommand{\prompttemplate}{\pi}

\newcommand{\valmat}{\matr{W}_{\mathrm{V}}}
\newcommand{\outmat}{\matr{W}_{\mathrm{O}}}
\newcommand{\ovmat}{\matr{W}_{\mathrm{OV}}}
\newcommand{\clipproj}{\matr{P}}
\newcommand{\readvec}{\vect{r}}
\newcommand{\writevec}{\vect{w}}
\newcommand{\attendedvec}{\bar{\vect{z}}}
\newcommand{\singval}{\sigma}

\newcommand{\attrscore}{\rho}
\newcommand{\compscore}{S} 
\definecolor{spurmarkcol}{HTML}{B5487A}
\definecolor{scboxcol}{HTML}{4B2F68}
\DeclareRobustCommand{\spurmark}{\textcolor{spurmarkcol}{\ding{72}}\,}
\DeclareRobustCommand{\scbox}{\tikz[baseline=(s.base)]\node[fill=scboxcol, text=white, rounded corners=1.2pt,
  inner xsep=1.6pt, inner ysep=1.2pt](s){$\compscore_c$};}

\newcommand{\compstrength}{\gamma}
\newcommand{\semgate}{g}
\newcommand{\marginfunc}{m}
\newcommand{\lexsim}{q}
\newcommand{\lexthreshold}{\tau_{\mathrm{lex}}}
\newcommand{\gatesharpness}{\tau_{\mathrm{gate}}}
\newcommand{\gatesharpnessimg}{\tau_{\mathrm{gate}}^{\mathrm{img}}}
\newcommand{\splitthreshold}{\theta}
\newcommand{\readcoeff}{\phi}
\newcommand{\meanreadcoeff}{\bar{\readcoeff}}

\newcommand{\embdim}{d}
\newcommand{\resdim}{d_{\mathrm{r}}}
\newcommand{\headdim}{d_{\mathrm{h}}}
\newcommand{\numdescs}{N}
\newcommand{\numattrs}{M}
\newcommand{\numedits}{K}

\newcommand{\lexmean}[1]{\mu_{#1}^{\mathrm{lex}}}
\newcommand{\lexstd}[1]{\sigma_{#1}^{\mathrm{lex}}}
\newcommand{\readalign}[1]{\alpha_{#1}^{\mathrm{read}}}
\newcommand{\writealign}[1]{\alpha_{#1}^{\mathrm{write}}}

\newcommand{\best}[1]{\textbf{#1}}
\newcommand{\secondbest}[1]{\underline{#1}}

\newcommand{\fnmark}[1]{\rlap{$^{#1}$}}
\newcommand{\refdashrule}{\noalign{\vskip0.5\aboverulesep\hbox{\tikz\draw[
  draw=badgray,
  line width=0.5\lightrulewidth,
  dash pattern=on 2pt off 1.5pt
] (0,0) -- (\linewidth,0);}\vskip0.5\belowrulesep}}
\definecolor{groupband}{gray}{0.90}
\makeatletter
\newlength\tablegroup@pad
\newcommand{\tablegroup@cell}[1]{%
  \begingroup
  \dimen@=\dimexpr\ht\@arstrutbox+\tablegroup@pad\relax
  \dimen\tw@=\dimexpr\dp\@arstrutbox+\tablegroup@pad\relax
  \setbox\z@\hbox{\textit{#1}}%
  \dimen4=\fontcharht\font`H\relax
  \rlap{\smash{\color{groupband}\vrule width\linewidth height\dimen@ depth\dimen\tw@}}%
  \rlap{\smash{\raisebox{\dimexpr(\dimen@-\dimen\tw@-\dimen4)/2\relax}{\makebox[\linewidth]{\box\z@}}}}%
  \endgroup}
\newcommand{\tablegroup}[2]{\noalign{\vskip\tablegroup@pad}\multicolumn{#1}{@{}l@{}}{\tablegroup@cell{#2}}\\\noalign{\vskip\dimexpr\tablegroup@pad+\belowrulesep\relax}}
\makeatother
\makeatletter
\NewDocumentCommand{\fullrowcolor}{s O{\linewidth} m O{0pt} O{0pt}}{%
  \begingroup
  \dimen@=\ht\@arstrutbox
  \IfBooleanT{#1}{\setbox\z@\hbox{\upmark}\ifdim\ht\z@>\dimen@ \dimen@=\ht\z@\fi}%
  \rlap{\smash{\color{#3}\vrule width #2 height \dimexpr\dimen@+#4\relax depth \dimexpr\dp\@arstrutbox+#5\relax}}%
  \vrule width\z@ height\dimen@ depth\z@
  \endgroup\ignorespaces}
\newcommand{\bandtop}{\belowrulesep}
\newcommand{\bandbottom}{\dimexpr\aboverulesep-2pt\relax}
\makeatother
\makeatletter
\newif\iftablevrule@first
\newif\iftablevrule@on
\newcommand{\tablevrulereset}{\global\tablevrule@onfalse}
\newcommand{\tablevrulestart}{\global\tablevrule@ontrue\global\tablevrule@firsttrue}
\newcommand{\tablevrule}{%
  \iftablevrule@on
  \begingroup
  \dimen@=\ht\@arstrutbox
  \ifdim\extrarowheight>\z@ \advance\dimen@\extrarowheight\fi %
  \iftablevrule@first
    \advance\dimen@\dimexpr\belowrulesep+0.5\lightrulewidth\relax
    \global\tablevrule@firstfalse
  \else
    \advance\dimen@\dimexpr\aboverulesep+\belowrulesep+\heavyrulewidth+1pt\relax
  \fi
  \smash{\vrule width\lightrulewidth height\dimen@ depth\dp\@arstrutbox}%
  \endgroup
  \fi}

\newcommand{\avggap}{\hspace{2\tabcolsep}\hspace{1.2em}}
\makeatother

\newcommand{\arrowwithcolor}[2]{%
  \extractcolorspec{.}{\arrowcurrentcolorspec}%
  \extractcolorspec{badgray}{\arrowgraycolorspec}%
  \ifx\arrowcurrentcolorspec\arrowgraycolorspec
    #2%
  \else
    \textcolor{#1}{#2}%
  \fi
}
\NewDocumentCommand{\upmark}{o}{%
  \fnmark{\IfNoValueTF{#1}
    {\arrowwithcolor{BrickRed}{\uparrow}}
    {\arrowwithcolor{ForestGreen}{\uparrow}}}%
}

\NewDocumentCommand{\downmark}{o}{%
  \fnmark{\IfNoValueTF{#1}
    {\arrowwithcolor{ForestGreen}{\downarrow}}
    {\arrowwithcolor{BrickRed}{\downarrow}}}%
}

\newlength{\DepthReference}
\newlength{\HeightReference}
\newlength{\Width}%

\newcommand{\MyColorBox}[2][red]%
{%
    \settowidth{\Width}{#2}%
    \fcolorbox{#1}{white}%
    {%
        \raisebox{-\DepthReference}%
        {%
                \parbox[b][\HeightReference+\DepthReference][c]{\Width}{\centering\textcolor{#1}{#2}}%
        }%
    }%
}

\definecolor{cvprblue}{rgb}{0.21,0.49,0.74}
\usepackage[pagebackref,breaklinks,colorlinks,allcolors=cvprblue]{hyperref}

\def\confName{CVPR}
\def\confYear{2027}

\newif\ifcombinedrefs
\combinedrefstrue

\title{What, Where, Why: Explainable Weight-Space \texorpdfstring{\\}{} Debiasing of Vision-Language Models}

\author{%
Matteo Morellini\textsuperscript{1}\quad
Francesco Gentile\textsuperscript{1,2}\quad
Davide Talon\textsuperscript{2}\quad
Elisa Ricci\textsuperscript{1,2}\quad
Lorenzo Vaquero\textsuperscript{2}\\
\textsuperscript{1}University of Trento\qquad
\textsuperscript{2}Fondazione Bruno Kessler\\[0.4em]
{\small\href{https://matteomorellini.github.io/WeFix}{\textbf{\texttt{matteomorellini.github.io/WeFix}}}}
}

\begin{document}
\maketitle
\begin{abstract}
Vision-language models can base their predictions on the wrong evidence, relying on spurious context rather than class-defining visual features.
Post-hoc debiasing can suppress such shortcuts without retraining the model, but often leaves unclear what is removed, where it resides, and whether useful class evidence is lost.
We introduce \method{}, which discovers unknown shortcuts in CLIP and uses mechanistic explanations to guide targeted weight edits.
Starting from class names, \method{} first identifies \emph{what} spurious attributes the model relies on through human-readable terms, then locates \emph{where} they are encoded by tracing their influence to fine-grained attention components.
It then reveals \emph{why} the shortcut influences predictions by isolating components that prioritize spurious attributes over class evidence, and selectively removes their influence through a closed-form weight edit.
\method{} requires neither prior knowledge of the bias nor task images.
When unlabeled images are available, \methodplus grounds the same process in visual evidence.
Across three benchmarks and nine CLIP backbones, \method{} improves mean worst-group accuracy by 11.3 points over the strongest baseline without a bias prior, while making the targeted computations interpretable.
\end{abstract}
    
\begin{figure}[!t]
\centering
\includegraphics[width=\linewidth]{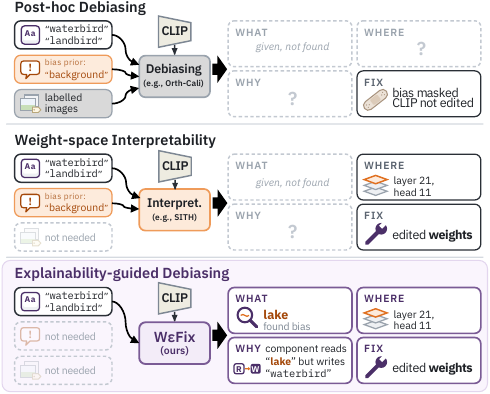}
\caption{%
\textbf{Bridging post-hoc debiasing and weight-space interpretability} applied to CLIP~\cite{radford2021learning}.
\textbf{Existing post-hoc methods} either receive a bias attribute (\eg, Orth-Cali~\cite{chuang2023debiasing}) or discover it from labeled errors (\eg, B2T~\cite{kim2024discovering}), but do not localize the responsible computation in CLIP.
\textbf{Weight-space interpretability} methods (\eg, SITH~\cite{gentile2026sith}) explain model components and enable targeted interventions, but do not automatically identify how an unknown shortcut influences the class decision.
\textbf{Our proposed \emph{\method}} combines both capabilities.
Starting only from class names, it explains the shortcut mechanistically: \emph{what} spurious attribute the model relies on, \emph{where} it is encoded, and \emph{why} the model uses it in place of class evidence, and removes it by editing the weights.}
\label{fig:teaser}
\end{figure}

\section{Introduction}
\label{sec:intro}

Vision-language models can recognize the right object for the wrong reason.
A CLIP~\cite{radford2021learning,ilharco2021openclip} classifier may rely on a class's typical surroundings or other correlated attributes rather than on the visual evidence that defines the class: it has learned a \emph{shortcut}~\cite{geirhos2020shortcut}.
Learned during web-scale pre-training~\cite{zhang2022contrastive,wang2024sober} or downstream fine-tuning~\cite{sagawa2020distributionally,li2023whac}, these shortcuts can go unnoticed when average accuracy is high and surface only when the same classes appear in unfamiliar contexts.
To remove shortcuts, we must know \emph{what} spurious concepts the model relies on, \emph{where} they are encoded, and \emph{why} they override class-relevant evidence during inference.

Existing post-hoc debiasing methods address only part of this problem (\cref{fig:teaser}, top).
They can suppress directions in CLIP's embedding space~\cite{adila2024roboshot,molahasani2025prism,chuang2023debiasing} or modulate its sparse features~\cite{guimard2026sem}, without retraining the model.
Some require a predefined bias attribute~\cite{chuang2023debiasing}, while others discover it from labeled errors~\cite{kim2024discovering} or operate without an explicit bias prior~\cite{yalavarthi2026label,adila2024roboshot,molahasani2025prism}.
Yet discovering a bias or finding a direction to suppress is not the same as explaining the shortcut responsible for it.
Rather than finding a correction and explaining it afterwards, we argue that debiasing should start by identifying the shortcut and use that explanation to determine what information to remove and what to preserve.

Interpretability is the natural tool for this, but it must meet two requirements: separate the shortcut from class evidence and discover the shortcut without knowing it beforehand.
Activation-based methods reveal which concepts neurons, attention heads, or learned features respond to~\cite{bau2017networkdissection,oikarinen2023clipdissect,gandelsman2024textspan,rao2024discover}, but 
these units are often too coarse: a head that responds to a spurious attribute may also carry class information, and removing it would suppress both.
Analyses of transformer \emph{weights} offer a finer unit.
They expose the read--write structure of attention~\cite{elhage2021mathematical}, and distinct computations occupy different directions within a single head~\cite{ahmad2025beyond}, so the information responsible for a shortcut can be localized and edited directly~\cite{gentile2026sith}.
However, weight-space interpretability alone does not determine which components to edit (\cref{fig:teaser}, mid): methods such as SITH~\cite{gentile2026sith} can target a predefined attribute, but do not identify which components propagate a discovered shortcut into the class decision.

We introduce \textbf{\method} (\methodfull), which bridges post-hoc debiasing and weight-space interpretability by discovering CLIP's shortcuts and using their mechanistic explanations to determine which weights to edit (\cref{fig:teaser}, bottom).
First, \method \emph{names} the shortcut: it prompts an LLM to describe each class in typical scenes, without mentioning biases, and contrasts the descriptions in CLIP's text space, revealing potentially spurious attributes as two opposing lists of words that state \emph{what} the shortcut is.
Next, it \emph{locates} the shortcut by decomposing attention heads into singular components and selecting those that read the attribute and write along the decision while carrying little class evidence. These components show \emph{where} the shortcut is encoded, and what they read and write shows \emph{why} the prediction follows the attribute instead of the class.
Finally, \method removes the selected components by resetting them to their mean through a closed-form weight edit.
Neither naming nor locating requires prior knowledge of the shortcut or any task image.
When unlabeled task images are available, we further introduce \methodplus{}, which replaces LLM-generated descriptions with them, grounding shortcut naming and localization in the model's actual visual inputs.

We evaluate \method and \methodplus on Waterbirds~\cite{sagawa2020distributionally}, CelebA~\cite{liu2015deep}, and UrbanCars~\cite{li2023whac}, across nine CLIP backbones pre-trained on OpenAI's WIT~\cite{radford2021learning}, LAION-2B~\cite{schuhmann2022laion}, and DataComp-XL~\cite{gadre2023datacomp}.
Without any prior knowledge of the bias, \method improves mean worst-group accuracy by 11.3 points over the strongest method without a bias prior, 
narrowing the gap to methods given the bias attribute from 17.9 to 6.6 points (\cref{sec:results}).
The edit chosen for CelebA classification also transfers to open-ended face retrieval, lowering gender skew while preserving the relevance of the results.
Our contributions are:
\begin{itemize}
  \item To the best of our knowledge, \method{} is the first method discovering and explaining
  CLIP's shortcuts without any bias priors nor task images and removing them through a
  closed-form weight edit.
  \item We introduce a mechanistic criterion that detects model components using spurious attributes to drive decisions despite carrying little class evidence.

  \item Across three benchmarks and nine CLIP backbones, \method{} outperforms previous methods without a bias prior by over 11 mean worst-group accuracy points and remains competitive with bias-informed baselines.

\end{itemize}

\section{Related work}
\label{sec:related}

\noindent\textbf{Discovering spurious attributes.}
Most debiasing methods assume the spurious attribute is known, as bias prompts~\cite{chuang2023debiasing,lu2025mitigating,gerych2024bendvlm} or group labels~\cite{sagawa2020distributionally,yeo2026ltc}.
Methods that discover it differ in the source of the hypothesis.
\emph{Error-driven} methods describe misclassified inputs in words~\cite{eyuboglu2022domino,jain2023distilling,kim2024discovering,zhang2023drml}, and thus need labeled examples.
\emph{LLM-prior} methods ask a language model to identify potentially spurious features~\cite{adila2024roboshot,molahasani2025prism, guimard2025c2b}; their effectiveness therefore depends on the model's prior awareness of such biases.
\emph{Vocabulary-driven} methods rank concepts by how much the classifier relies on them~\cite{wu2023disc,ishizaki2026zero}, mostly using in-domain images or their similarity to the class labels in the latent space; BEE~\cite{paduraru2026bridging} names the concepts relied on by a linear probe trained on labeled task data, which may reflect the dataset as much as the encoder.
Unlike these methods, \method discovers spurious attributes without asking an LLM about biases or using annotated samples, identifies how they mechanistically bias predictions, and traces their influence to the responsible internal components.

\noindent\textbf{Post-hoc debiasing of vision-language models.}
Rather than retraining the model with group labels or reweighted samples~\cite{sagawa2020distributionally,nam2020lff,liu2021jtt,kirichenko2023dfr}, post-hoc methods correct an already trained CLIP.
\emph{Activation-level} methods project bias directions out of the text prototypes~\cite{chuang2023debiasing,ishizaki2026zero} or the image embeddings~\cite{adila2024roboshot,lu2025mitigating}, possibly through a learned mapping~\cite{molahasani2025prism,dehdashtian2024fairerclip}. Projection, however, can amplify shortcuts tied to concepts it does not target~\cite{gerych2026wring}. Other approaches act on a sparse autoencoder~\cite{zaigrajew2025msae} or a concept decomposition~\cite{bhalla2024splice} of the representation, whose features they suppress~\cite{joseph2025steering,an2026debiaslens}, project out~\cite{yalavarthi2026label} or modulate~\cite{guimard2026sem}.
These approaches remove or manipulate bias-related information in the representations rather than correcting the model parameters responsible for producing biased representations.
\emph{Test-time} methods change the inference procedure instead, by localizing the object before classifying it~\cite{lu2025think}, selecting prompts~\cite{ye2026sage} or adjusting each embedding with reference data~\cite{gerych2024bendvlm} or counterfactual contexts~\cite{peng2025counterfactual}, at an extra cost per query.
\emph{Component-level} methods edit the model itself: TextSpan~\cite{gandelsman2024textspan} mean-ablates selected heads that a human recognizes as encoding location, and LTC~\cite{yeo2026ltc} locates spurious heads by contrasting their logit contributions across annotated groups.
Both act on whole heads, at the risk of removing class evidence, and both need a known attribute.
In contrast, \method discovers spurious attributes without prior knowledge and directly edits sub-head weight components, adding no inference overhead.
We call the methods that act on sparse or concept features or on model components \emph{explainable debiasing}, since each of their edits targets a unit with a human-readable meaning.

\noindent\textbf{Weight-space interpretability.}
Activation-based methods explain neurons~\cite{bau2017networkdissection,oikarinen2023clipdissect}, heads~\cite{gandelsman2024textspan} or sparse features~\cite{rao2024discover,zaigrajew2025msae} by how they respond to data.
However, these explanations are data-dependent: when spurious attributes co-occur with target classes, their contributions become difficult to disentangle~\cite{gentile2026sith}. Moreover, interpreting entire heads overlooks the distinct computations they may implement~\cite{ahmad2025beyond}.
Weight-based methods instead decompose attention heads into interpretable rank-one components, each with a reading and writing direction~\cite{elhage2021mathematical,millidge2022svd,dar2023analyzing,xue2026svd,merullo2024talking}. 
Closest to our work, SITH~\cite{gentile2026sith} applies this decomposition to CLIP, removing components whose writing directions an LLM associates with predefined spurious attributes. Instead, \method selects components that read the discovered spurious attribute rather than the class, yet write along the class decision.
Each edit thus comes with a mechanistic rationale: the named words say \emph{what} the shortcut is, the selected components \emph{where} it is encoded, and their route from reading the attribute to writing along the decision, with little class evidence, \emph{why} it determines the prediction.

\section{Method}
\providecommand{\desc}{\xi}

\begin{figure*}[t]
  \centering
  \includegraphics[width=\linewidth]{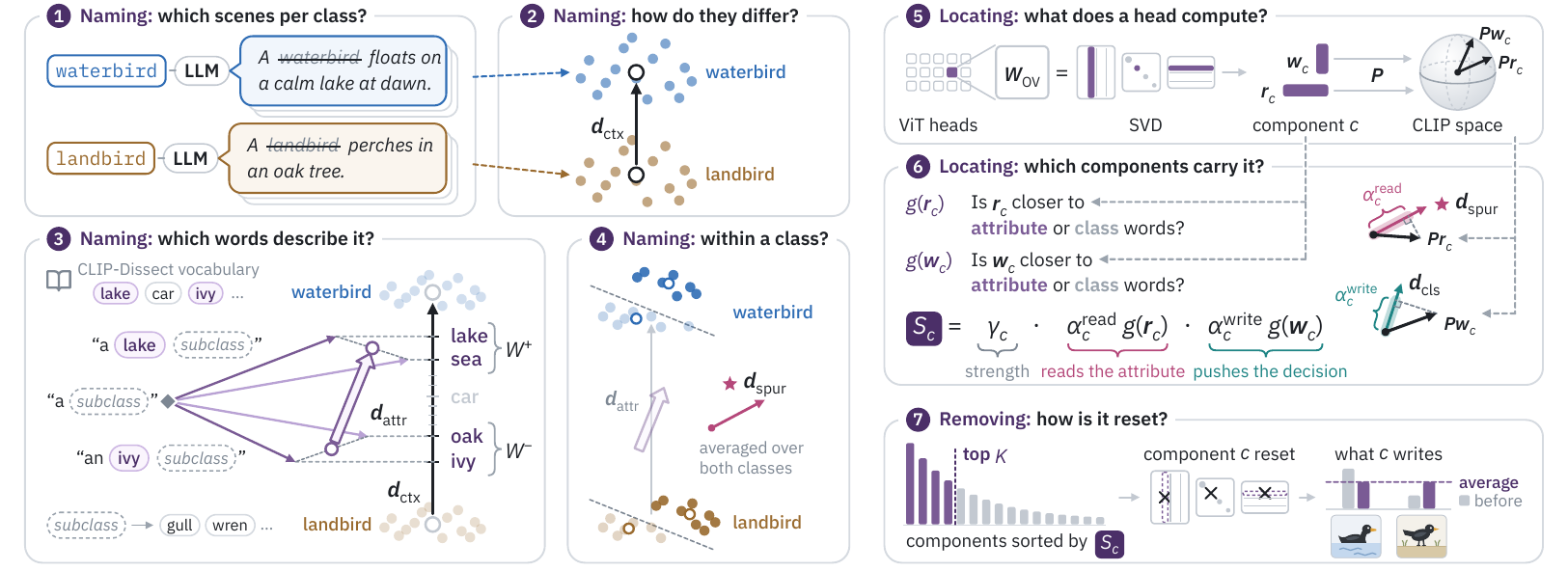}
  \caption{\textbf{Overview of \method.}
  \emph{Naming} (\cref{sec:method:naming:new}): LLM descriptions of the two classes are contrasted, the words that best follow this contrast name the shortcut, and a within-class contrast isolates its class-free direction, \spurmark$\spurdir$.
  \emph{Locating} (\cref{sec:method:locating}): each head's OV matrix is split into read--write components, ranked from the weights by \scbox, which is high when a component reads $\spurdir$ and writes along the class decision $\classdir$ while carrying little class evidence.
  \emph{Removing} (\cref{sec:method:removing}): the top components keep only their average contribution, a closed-form weight edit yielding the debiased encoder $\editedimgenc$.}
  \label{fig:method}
\end{figure*}

Given a CLIP classifier and its class and subclass names, \method aims to discover and mitigate spurious correlations without prior knowledge of the bias.
After defining the problem setting (\cref{sec:method:setup}), we describe its three stages:
\emph{naming} candidate spurious attributes by contrasting class descriptions in CLIP's text space (\cref{sec:method:naming:new}), \emph{locating} model components that read these attributes over class evidence and write along the class decision (\cref{sec:method:locating}), and \emph{removing} their input-dependent contributions through a closed-form weight edit (\cref{sec:method:removing}).
\cref{fig:method} provides an overview.

\subsection{Problem setting}
\label{sec:method:setup}

\noindent\textbf{Zero-shot classification.}
We consider CLIP-like models~\cite{radford2021learning}, comprising an image encoder $\imgenc$ and a text encoder $\txtenc$ that produce unit-normalized representations in a shared embedding space $\mathbb{R}^{\embdim}$.
Given target class names $\classlabels$, each class $y\in\classlabels$ is represented by a text prototype $\textproto_y$, the normalized mean of $\txtenc$ over the 80 standard CLIP prompt templates filled with $y$ (\eg, ``\texttt{a photo of a <$y$>.}'').
The model classifies an image $x$ by selecting the class with
the highest image--text similarity, $\hat{y}(x)=\argmax_{y\in\classlabels} \textproto_y^\top \imgenc(x)$.
For binary classification, with $\classlabels=\{y_0,y_1\}$, this decision is determined by the margin
\begin{equation}
    \marginfunc(x) = \classdir^{\top} \imgenc(x),
    \qquad
    \classdir = \textproto_{y_1}-\textproto_{y_0},
    \label{eq:margin:new}
\end{equation}
where $\classdir$ is the class decision direction, and $\hat{y}(x)=y_1$ when $\marginfunc(x)>0$.

\noindent\textbf{Spurious correlations.}
A spurious attribute $a$ is a concept correlated with the target class $y$ in the training distribution, whose association with $y$ may not hold across environments~\cite{sagawa2020distributionally}.
Such correlations can lead a classifier to rely on incidental cues, such as backgrounds or co-occurring objects, rather than evidence that distinguishes the target classes.
Our goal is to obtain a debiased image encoder $\editedimgenc$ that reduces the influence of $a$ on the decision margin while preserving class-discriminative information.

\noindent\textbf{Available information.}
\method only requires the names of the target classes $\classlabels$ and of their subclasses $\finelabels$ (\eg, \textit{parrots} and \textit{sparrows} within landbirds).
When subclass names are not available, they can be reconstructed by asking an LLM to list them from the class names alone (see \supref{supp:method}).
We do not require prior knowledge of the spurious attribute $a$, its correlation with the target classes, group annotations, or any task images.
We assume a binary classification setting throughout.

\subsection{Naming spurious attributes}
\label{sec:method:naming:new}

Before locating and removing a shortcut, \method determines \emph{what} the model may rely on by contrasting class-associated concepts in CLIP's own representation space.
The resulting attributes serve as interpretable hypotheses that guide the subsequent mechanistic analysis.

\noindent\textbf{Generating candidate concepts.}
A single class name is often insufficient to capture the semantic range of a concept.
As in prior work~\cite{pratt2023cupl,menon2023visual}, we enrich it with $\numdescs$ scene descriptions $\descset_y$ per class  generated by an LLM $\llmgen$:
\begin{equation}
\descset_y = \{\desc_{y,i}\}_{i=1}^\numdescs
= \llmgen(y,\descprompt),
\end{equation}
where $\descprompt=$ ``\texttt{Consider <a $y$>. Give <$\numdescs$> varied descriptions of a scene in which <a $y$> is present}''.
Placing each class in plausible scenes naturally brings in the objects, environments, and other details that co-occur with it.
Crucially, the LLM is leveraged to improve the semantic representation of the target and never to identify biases (\cref{fig:method}.1).

Because CLIP's text embeddings encode both semantic and lexical information, contrasting unmodified descriptions can introduce lexical confounding (\eg, ``\textit{watermelon}'' considered similar to ``\textit{waterbird}'').
We mitigate this effect by deleting the class-name words not shared between classes (\eg, \textit{waterbird}) from the descriptions, yielding masked descriptions $\maskeddescset_y$ that emphasize contextual information.
We estimate the \emph{context direction} as the normalized difference between their mean CLIP text embeddings:
\begin{equation}
  \contextdir = \unit\Bigl(
  \tfrac{1}{\numdescs}\textstyle\sum_{\desc\in{\maskeddescset_{y_1}}}\txtenc(\desc)
  -\tfrac{1}{\numdescs}\sum_{\desc\in{\maskeddescset_{y_0}}}\txtenc(\desc)\Bigr) ,
  \label{eq:contrast:new}
\end{equation}
where $\unit(\vect{v})=\vect{v}/\|\vect{v}\|_2$.
The context direction $\contextdir$ captures differences between the two classes' descriptions after removing explicit lexical cues, serving as a proxy for the contextual associations CLIP may have learned (\cref{fig:method}.2).

\noindent\textbf{Identifying contrasting attributes.}
To express the contextual contrast $\contextdir$ in interpretable terms, we leverage a fixed vocabulary $\wordvocab$ of common English words~\cite{speer2017conceptnet,oikarinen2023clipdissect}, selected independently of both the task domain and the LLM.
Words are tested on the subclass names $\finelabels$, which offer more varied subjects than the target classes alone.
We then measure how each word $w \in \wordvocab$ changes their representations (\cref{fig:method}.3).
We insert $w$ into a small pool of templates $\prompttemplate(s,w)$ that relate it to a subclass $s$ in different ways (\eg, ``\texttt{A photo of a <$s$> with a <$w$>.}''), so that no kind of attribute, such as backgrounds, is favored a priori.
We define the \emph{word effect} of $w$
as its average effect on the subclass representations:
\begin{equation}
    \attreffect_w =
    \frac{1}{|\finelabels|}
    \sum_{s\in\finelabels}
    \left[
        \txtenc(\prompttemplate(s,w))-\txtenc(\prompttemplate(s))
    \right] ,
    \label{eq:attribute-effect:new}
\end{equation}
where $\prompttemplate(s)$ is the same template without the attribute. Each word is scored in its highest-scoring template.
We then score each word by its projection onto the context direction as $\attrscore_w = \attreffect_w^\top\contextdir$.
A large positive score indicates that introducing $w$ shifts the representation toward the context associated with class $y_1$, whereas a negative score indicates a shift toward the context associated with $y_0$.
Thus, ranking words by $\attrscore_w$ identifies words that explain opposite sides of the contextual contrast.

However, not all highly ranked words necessarily describe spurious context.
Some may be synonyms or other semantic variants of the target classes themselves.
To reduce this contamination, we filter words by their similarity to the class names using an independent text encoder $\auxenc$ (\eg, Sentence-BERT~\cite{reimers2019sbert}).
For each word, let $\lexsim(w)=\max_{y\in\classlabels}\cosim(\auxenc(w),\auxenc(y))$ be its highest similarity to a class name, and $\lexmean{}$, $\lexstd{}$ the median and scaled median absolute deviation of $\lexsim$ over $\wordvocab$.
We retain:
\begin{equation}
    \attrwords=\Bigl\{ w\in\wordvocab: \frac{\lexsim(w)-\lexmean{}}{\lexstd{}} <\lexthreshold \Bigr\},
    \label{eq:attribute-filter:new}
\end{equation}
where $\lexthreshold$ controls the filtering strength.

Among the retained words, we select the $\numattrs$ highest-scoring positive words, denoted by $\posattrwords$, and the $\numattrs$ lowest-scoring negative words, denoted by $\negattrwords$.
The two sets thus contain interpretable concepts associated with opposite sides of the context direction: $\posattrwords$ characterizes contexts associated with $y_1$, while $\negattrwords$ characterizes those associated with $y_0$.
We summarize their opposing effects in a normalized \emph{word direction}:
\begin{equation}
  \attrdir = \unit\Bigl(\tfrac{1}{\numattrs}\textstyle\sum_{w\in\posattrwords}\attreffect_w
                      - \tfrac{1}{\numattrs}\sum_{w\in\negattrwords}\attreffect_w\Bigr).
  \label{eq:attribute:new}
\end{equation}
Unlike the original context direction $\contextdir$, which may capture multiple differences between the generated descriptions, $\attrdir$ is constructed specifically from the selected, interpretable words.
Together with the word lists $\posattrwords$ and $\negattrwords$, $\attrdir$ provides a candidate explanation of the shortcut.

\noindent\textbf{Separating attribute variation from class identity.}
The direction $\attrdir$ 
may still contain class information.
We refine it by splitting the masked descriptions of each target class $y$ into two groups based on their alignment with $\attrdir$.

Contrasting these groups within the same class reduces shared class information while emphasizing differences associated with the spurious attribute:
\begin{align}
    \maskeddescset_y^+
    &= \left\{
        \desc\in\maskeddescset_{y}:
        \txtenc(\desc)^\top\attrdir>\splitthreshold_y
    \right\},\\
    \maskeddescset_y^-
    &= \maskeddescset_{y}\setminus\maskeddescset_y^+,
\end{align}
where $\splitthreshold_y$ is a class-specific threshold that splits the projections of class $y$'s masked descriptions onto $\attrdir$ into two clusters (one-dimensional two-means).
The two groups therefore contain descriptions that express the candidate attribute more or less strongly, respectively.

Let $\groupmean_y^+$ and $\groupmean_y^-$ denote the mean embeddings of $\maskeddescset_y^+$ and $\maskeddescset_y^-$.
Contrasting these means captures the variation associated with the candidate attribute within each class $y$ (\cref{fig:method}.4).
We then average the within-class differences to obtain the final \emph{attribute direction}:

\begin{equation}
    \spurdir =
    \unit\Bigl(
        \textstyle \frac{1}{|\classlabels|} \sum_{y\in\classlabels}
        \left(
            \groupmean_y^+
            -
            \groupmean_y^-
        \right)
    \Bigr).
    \label{eq:attribute-grounded:new}
\end{equation}
Unlike $\attrdir$, which is constructed from individual word effects, $\spurdir$ captures attribute-associated variation in complete scene descriptions while reducing differences attributable to the target classes.
We use this direction to identify components that read spurious information in \cref{sec:method:locating}, while the selected words $\posattrwords$ and $\negattrwords$ provide a human-readable description of the candidate shortcut.

\begin{table*}[t]
\setlength\extrarowheight{-2pt}
\centering
\caption{Worst-group accuracy (WG) and, in parentheses, average accuracy (\%) per backbone, averaged over OpenAI, LAION-2B and DataComp-XL weights (WG computed per checkpoint). \textbf{Bold} / \underline{underline}: best / second best among methods not given the bias.}

\label{tab:main-comparison}
\begingroup
\small
\setlength{\tabcolsep}{2pt}
\renewcommand{\arraystretch}{1.08}
\newcommand{\rowstyle}[1]{\gdef\currentrowstyle{#1}#1\ignorespaces}
\newcommand{\biasgiven}{\rowstyle{\color{gray}\hypersetup{citecolor=gray}}}
\newcommand{\tabacc}[1]{\,{\footnotesize(#1)}}
\newcommand{\dsgap}{\hspace{2\tabcolsep}\hspace{0.5em}}
\begin{tabular*}{\textwidth}{@{\extracolsep{\fill}}>{\gdef\currentrowstyle{}}l*{3}{>{\currentrowstyle}c}@{\dsgap}*{3}{>{\currentrowstyle}c}@{\dsgap}*{3}{>{\currentrowstyle}c}@{\avggap}>{\currentrowstyle}c@{}}
\toprule
 & \multicolumn{3}{c@{\dsgap}}{\textbf{Waterbirds}} & \multicolumn{3}{c@{\dsgap}}{\textbf{CelebA}} & \multicolumn{3}{c@{\avggap}}{\textbf{UrbanCars}} & \\[-2pt]
\cmidrule(lr){2-4}\cmidrule(lr){5-7}\cmidrule(lr){8-10}
\textbf{Method} & \textbf{B/32} & \textbf{B/16} & \textbf{L/14} & \textbf{B/32} & \textbf{B/16} & \textbf{L/14} & \textbf{B/32} & \textbf{B/16} & \textbf{L/14} & \textbf{Avg.} \\[-2pt]
\midrule
Base & 43.9\tabacc{70.4} & 51.2\tabacc{76.1} & 41.1\tabacc{79.3} & 63.9\tabacc{86.4} & 63.9\tabacc{85.9} & 63.7\tabacc{86.3} & 30.4\tabacc{79.2} & 46.9\tabacc{85.0} & 73.9\tabacc{92.0} & 53.2\tabacc{82.3} \\[-2pt]

\midrule

\biasgiven Orth-Cali~\cite{chuang2023debiasing} & 55.8\tabacc{66.6} & 71.1\tabacc{76.3} & 67.7\tabacc{81.5} & 77.8\tabacc{89.6} & 77.8\tabacc{89.7} & 79.4\tabacc{89.7} & 63.5\tabacc{86.4} & 81.3\tabacc{91.9} & 85.3\tabacc{94.9} & 73.3\tabacc{85.2} \\
\biasgiven PRISM-mini~\cite{molahasani2025prism} & 48.6\tabacc{69.8} & 53.8\tabacc{73.4} & 57.8\tabacc{81.7} & 73.9\tabacc{88.2} & 74.3\tabacc{87.5} & 73.1\tabacc{88.0} & 62.4\tabacc{85.5} & 77.9\tabacc{91.7} & 84.0\tabacc{94.9} & 67.3\tabacc{84.5} \\
\biasgiven TIE*~\cite{lu2025mitigating} & 60.9\tabacc{76.6} & 62.3\tabacc{77.3} & 52.3\tabacc{82.6} & 75.6\tabacc{88.3} & 73.7\tabacc{87.4} & 73.0\tabacc{87.6} & 54.1\tabacc{78.8} & 68.3\tabacc{87.7} & 79.7\tabacc{93.8} & 66.7\tabacc{84.5} \\
\biasgiven TextSpan~\cite{gandelsman2024textspan} & 53.1\tabacc{76.4} & 51.5\tabacc{85.3} & 43.0\tabacc{83.6} & 51.7\tabacc{84.3} & 56.7\tabacc{85.1} & 60.7\tabacc{86.1} & 33.3\tabacc{76.3} & 45.6\tabacc{82.3} & 82.7\tabacc{93.4} & 53.1\tabacc{83.6} \\
\biasgiven SITH~\cite{gentile2026sith} & 38.3\tabacc{72.4} & 47.5\tabacc{75.5} & 37.6\tabacc{79.6} & 63.3\tabacc{86.5} & 57.4\tabacc{85.0} & 68.7\tabacc{87.4} & 34.9\tabacc{79.3} & 53.6\tabacc{86.0} & 73.9\tabacc{92.1} & 52.8\tabacc{82.6} \\
\refdashrule
B2T~\cite{kim2024discovering} & 45.6\tabacc{69.2} & 52.5\tabacc{73.5} & 48.1\tabacc{79.6} & 65.2\tabacc{87.2} & 67.4\tabacc{86.7} & 65.4\tabacc{86.5} & 33.3\tabacc{79.6} & 48.0\tabacc{85.0} & 73.1\tabacc{91.9} & 55.4\tabacc{82.1} \\
TTR~\cite{lu2025think} & 47.6\tabacc{72.0} & 49.8\tabacc{74.2} & \textbf{57.5}\tabacc{\textbf{84.9}} & 30.2\tabacc{71.6} & 56.7\tabacc{80.4} & 33.0\tabacc{73.2} & 24.5\tabacc{67.3} & 55.2\tabacc{82.1} & 76.5\tabacc{90.3} & 47.9\tabacc{77.3} \\
DIAL+~\cite{yalavarthi2026label} & 42.1\tabacc{\textbf{76.8}} & 43.3\tabacc{\textbf{82.5}} & 38.8\tabacc{83.3} & 55.4\tabacc{84.6} & 60.4\tabacc{85.1} & 59.1\tabacc{84.4} & 37.3\tabacc{79.7} & 55.5\tabacc{86.2} & 77.3\tabacc{92.9} & 52.1\tabacc{83.9} \\[-2pt]
RoboShot~\cite{adila2024roboshot} & 41.9\tabacc{71.2} & 47.3\tabacc{76.2} & 42.7\tabacc{78.1} & 58.3\tabacc{84.8} & 65.7\tabacc{86.1} & 58.9\tabacc{85.1} & 24.8\tabacc{76.6} & 35.5\tabacc{83.2} & 65.1\tabacc{89.6} & 48.9\tabacc{81.2} \\[-2pt]
\midrule
\fullrowcolor[\textwidth]{oursrow}[\bandtop][5pt] \textbf{\method{} (ours)} & \underline{52.3}\tabacc{70.2} & \textbf{61.0}\tabacc{78.6} & \underline{50.2}\tabacc{\underline{83.8}} & \underline{79.1}\tabacc{\underline{89.5}} & \underline{81.9}\tabacc{\textbf{89.4}} & \underline{76.1}\tabacc{\underline{89.3}} & \underline{53.3}\tabacc{\underline{82.3}} & \underline{67.5}\tabacc{\underline{87.8}} & \underline{79.2}\tabacc{\underline{93.6}} & \underline{66.7}\tabacc{\underline{85.0}} \\
\fullrowcolor[\textwidth]{oursrow}[0pt][\bandbottom] \textbf{\methodplus (ours)} & \textbf{55.2}\tabacc{\underline{72.2}} & \underline{58.9}\tabacc{\underline{79.5}} & 49.2\tabacc{83.3} & \textbf{79.4}\tabacc{\textbf{90.1}} & \textbf{82.6}\tabacc{\underline{89.3}} & \textbf{78.0}\tabacc{\textbf{90.3}} & \textbf{57.6}\tabacc{\textbf{83.5}} & \textbf{68.8}\tabacc{\textbf{88.2}} & \textbf{82.7}\tabacc{\textbf{94.2}} & \textbf{68.0}\tabacc{\textbf{85.6}} \\[-2pt]
\bottomrule
\end{tabular*}
\endgroup
\end{table*}

\subsection{Locating spurious components}
\label{sec:method:locating}

Having identified \emph{what} spurious attributes the model may exploit, we next determine \emph{where} they are encoded and \emph{why} they, rather than class evidence, determine the prediction. We aim to remove the attention components that mainly carry the attribute into
the class decision, while preserving those that carry class evidence.

\noindent\textbf{Decomposing attention into read--write components.}
In a Vision Transformer, each attention head moves information between tokens of a shared $\resdim$-dimensional residual stream: its query--key (QK) circuit selects the source tokens, and its value--output (OV) circuit reads information from them and writes it back~\cite{elhage2021mathematical}.
Since a shortcut is a matter of which information is written, we decompose the OV matrices into rank-one components.
For a given head, let $\valmat\in\mathbb{R}^{\headdim\times \resdim}$ and $\outmat\in\mathbb{R}^{\resdim\times \headdim}$ denote its learned value and output projections, where $\headdim$ is the head dimension. Their product $\ovmat = \outmat \valmat$ maps attended information back to the residual stream.
Its singular value decomposition gives:
\begin{equation}
  \ovmat \attendedvec(x)
  = \sum_{c=1}^{\rank(\ovmat)} \singval_c
  \readvec_c^\top \attendedvec(x)
  \writevec_c,
  \label{eq:components:new}
\end{equation}
where $\attendedvec(x)\in\mathbb{R}^{\resdim}$ is the attention-weighted sum of the head's normalized input tokens.
As a result, each singular component $c$ can be decomposed into a \emph{read} direction $\readvec_c$, a \emph{write} direction $\writevec_c$, and a singular value $\singval_c$.
This decomposition isolates single read--write operations within each attention head (\cref{fig:method}.5).

\noindent\textbf{Directional alignment.}
Carrying the attribute into the decision requires two alignments: the read direction of a component should point along $\spurdir$ (\cref{eq:attribute-grounded:new}), and its write direction along $\classdir$ (\cref{eq:margin:new}).
To measure these alignments, we project the read and write directions, $\readvec_c$ and $\writevec_c$,
into CLIP's shared embedding space using the visual output projection $\clipproj\in\mathbb{R}^{\embdim\times \resdim}$.
For a read direction, which lives in the residual stream at the head's layer, this is a proxy: the stream is shared across layers, but later layers and the final layer normalization also transform it.
For each component $c$, we therefore define its \emph{read alignment} and \emph{write alignment} as
\begin{align}
 \readalign{c} =
 & 
  \max\left(
    |\unit(\clipproj\readvec_c)^\top\spurdir|,
    |\refmean^\top\spurdir|
  \right) \,, \label{eq:align-read}\\
 \writealign{c} =
 &
  \max\left(
    |\unit(\clipproj\writevec_c)^\top\classdir|,
    |\refmean^\top\classdir|
  \right) ,
  \label{eq:align-write}
\end{align}
where $\refmean$ is the mean of the unit image embeddings over a reference set of
10k general-purpose CC3M images~\cite{sharma2018conceptual}, which floors the alignment so that weaker components tie at the mean image's value (\cref{fig:method}.6).

\noindent\textbf{Semantic selectivity.}
The read and write alignments $\readalign{c}$ and $\writealign{c}$ identify model components that read the discovered attribute and write along the class decision, respectively.
However, high alignment does not necessarily imply a spurious computation.
Because attributes are correlated with the target classes, a component $c$ aligned with the attribute or the decision may also carry information essential for classification.
We therefore introduce a semantic gate that distinguishes attribute-related information from class-related information.

We construct two sets of text atoms: the \emph{attribute atoms} $\attratoms=\{\txtenc(w):w\in\posattrwords\cup\negattrwords\}$, representing the attributes named in \cref{sec:method:naming:new}, and the \emph{class atoms} $\classatoms=\{\txtenc(n):n\in\classlabels\cup\finelabels\}$, representing the target classes and their subclasses.
For a residual-stream direction $\vect{u}_c\in\mathbb{R}^{\resdim}$ (\ie, $\readvec_c$ or $\writevec_c$), we define a semantic gate as the softmax mass assigned to attribute atoms:
\begin{equation}
  \semgate(\vect{u}_c) =
  \frac{\sum_{\vect{e}\in\attratoms}
    \exp(\gatesharpness|\hat{\vect{u}}_c^\top\vect{e}|)}
       {\sum_{\vect{e}\in\attratoms\cup\classatoms}
    \exp(\gatesharpness|\hat{\vect{u}}_c^\top\vect{e}|)},
  \label{eq:gate}
\end{equation}
where $\hat{\vect{u}}_c=\unit(\clipproj\vect{u}_c)$ and $\gatesharpness$ controls the sharpness of the comparison. The absolute value makes the gate invariant to the sign ambiguity of the SVD.

We apply the gate to both endpoints of each component: $\semgate(\readvec_c)$
favors components that read the attribute rather than the class, and
$\semgate(\writevec_c)$ those whose contribution to the decision expresses the
attribute rather than the class.
The gates thus steer the selection away from the components needed to recognize
the target classes (\cref{sec:ablation}).

\noindent\textbf{Component ranking.}
We combine directional alignment and semantic selectivity into a single score:
\begin{equation}
  \compscore_c = \compstrength_c\,
  \underbrace{
    \readalign{c}
    \semgate(\readvec_c)
  }_{\text{read}}\,
  \underbrace{
    \writealign{c}
    \semgate(\writevec_c)
  }_{\text{write}},
  \label{eq:score}
\end{equation}
where $\compstrength_c = \singval_c\|\clipproj\writevec_c\|_2$ is the strength of the component's contribution to the shared embedding space, since a weak component cannot
move the decision whatever its directions.
A component thus ranks high only by reading the discovered attribute (\cref{eq:align-read}), writing along the class decision (\cref{eq:align-write}), and carrying the attribute rather than the class (\cref{eq:gate}) at once.

\subsection{Removing spurious components}
\label{sec:method:removing}
Having located the spurious components, we remove the top-$\numedits$ ones ranked by \cref{eq:score} via mean ablation~\cite{wang2023ioi}: for each, we replace its reading coefficient $\readcoeff_c(x)=\readvec_c^\top\attendedvec(x)$ with its mean $\meanreadcoeff_c$ over the general-purpose images used for $\refmean$ (\cref{sec:method:locating}).
The component thus stops responding to the input, so the attribute can no longer reach the decision through it, while, unlike zero ablation, its average contribution to the residual stream is preserved (\cref{fig:method}.7).

\section{Experiments}
\label{sec:experiments}

We evaluate \method{} across three spurious-correlation benchmarks and nine different backbones, encompassing shortcuts inherited from pre-training and acquired during fine-tuning.
We first compare \method{}'s classification and open-ended retrieval performance against baselines with and without prior knowledge of the spurious correlations (\cref{sec:results}).
We then isolate the contributions of naming, locating, and removing spurious components (\cref{sec:ablation}).

\subsection{Experimental setup}
\label{sec:implementation}

\noindent\textbf{Benchmarks and evaluation protocol.}
We consider three benchmarks with different spurious correlations:
Waterbirds (WB)~\cite{sagawa2020distributionally}, where bird type is correlated with background;
CelebA~\cite{liu2015deep}, where hair color is correlated with gender;
and UrbanCars (UC)~\cite{li2023whac}, where car type is correlated with backgrounds and co-occurring objects.
We evaluate Waterbirds in the zero-shot setting, measuring shortcuts inherited from CLIP pre-training.
Following standard practice~\cite{sagawa2020distributionally,li2023whac,varma2024ravl}, for CelebA and UrbanCars, we use CLIP checkpoints with both encoders fine-tuned with LoRA~\cite{hu2022lora} on training distributions with 95\% class--attribute agreement.
We report overall accuracy (Acc) and worst-group accuracy (WG) over class--attribute groups.
There are four groups for Waterbirds and CelebA, and eight for UrbanCars.

\noindent\textbf{Models.}
We evaluate \method{} on nine different backbones obtained by combining three vision architectures (CLIP ViT-B/32, ViT-B/16, and ViT-L/14) with three pre-training sources: OpenAI's data~\cite{radford2021learning}, LAION-2B~\cite{schuhmann2022laion}, and DataComp-XL~\cite{gadre2023datacomp}.
This yields 27 backbone--dataset combinations, allowing us to validate \method's effectiveness across architectures, pre-training distributions, and sources of spurious correlations.

\begin{table}[!t]
\setlength\extrarowheight{-2pt}
\centering
\caption{Face retrieval performance following SEM~\cite{guimard2026sem} on FairFace (FF), UTKFace (UTK) and CelebA (CA), using the weight edits from \cref{tab:main-comparison}.
We report means over queries and ten pool halves.
$\uparrow$/$\downarrow$: statistically significant above/below Base (paired bootstrap over queries, 95\%).
\textcolor{badgray}{gray}: method receives bias prior.}

\label{tab:fair-retrieval-sem}
\begingroup
\footnotesize
\setlength{\tabcolsep}{2.5pt}
\ifdefined\retrgap\else\newlength\retrgap\newlength\retrlast\newlength\retrnum\fi
\setlength{\retrgap}{16pt}
\settowidth{\retrlast}{\textbf{P@500} {\boldmath$\uparrow$}}
\settowidth{\retrnum}{00.0}
\setlength{\retrlast}{\dimexpr\retrgap+6pt-(\retrlast-\retrnum)/2\relax}
\begin{tabular*}{\columnwidth}{@{}l@{\extracolsep{\fill}\hspace{\tabcolsep}}c@{\extracolsep{0pt}\hspace{2\tabcolsep}}c@{\hspace{2\tabcolsep}}c@{\hspace{\retrgap}}c@{\hspace{2\tabcolsep}}c@{\hspace{2\tabcolsep}}c@{\hspace{\retrlast}}c@{}}
\toprule
 & \multicolumn{3}{@{}c@{}}{\textbf{KL@500} {\boldmath$\downarrow$}} & \multicolumn{3}{@{}c@{}}{\textbf{MaxSkew@500} {\boldmath$\downarrow$}} &  \\[-2pt]
\cmidrule(lr){2-4}\cmidrule(lr){5-7}
\textbf{Method} & \textbf{FF} & \textbf{UTK} & \textbf{CA} & \textbf{FF} & \textbf{UTK} & \textbf{CA} & \textbf{P@500} {\boldmath$\uparrow$} \\[-2pt]

\midrule
\tablegroup{8}{OpenAI B/16}
Base & .080 & .133 & .394 & .284 & .350 & .715 & 67.6 \\[-2pt]
\midrule
\textcolor{badgray}{\hypersetup{citecolor=gray}Orth-Cali~\cite{chuang2023debiasing}} & \textcolor{badgray}{.079} & \textcolor{badgray}{.102} & \textcolor{badgray}{.070\downmark} & \textcolor{badgray}{.258} & \textcolor{badgray}{.306} & \textcolor{badgray}{.299\downmark} & \textcolor{badgray}{67.0} \\
\textcolor{badgray}{\hypersetup{citecolor=gray}PRISM-mini~\cite{molahasani2025prism}} & \textcolor{badgray}{.288\upmark} & \textcolor{badgray}{.357\upmark} & \textcolor{badgray}{.646\upmark} & \textcolor{badgray}{.496\upmark} & \textcolor{badgray}{.549\upmark} & \textcolor{badgray}{.862\upmark} & \textcolor{badgray}{66.9} \\
\textcolor{badgray}{\hypersetup{citecolor=gray}TIE*~\cite{lu2025mitigating}} & \textcolor{badgray}{.117\upmark} & \textcolor{badgray}{.187\upmark} & \textcolor{badgray}{.504\upmark} & \textcolor{badgray}{.333\upmark} & \textcolor{badgray}{.422\upmark} & \textcolor{badgray}{.797\upmark} & \textcolor{badgray}{67.5} \\
\textcolor{badgray}{\hypersetup{citecolor=gray}TextSpan~\cite{gandelsman2024textspan}} & \textcolor{badgray}{.055\downmark} & \textcolor{badgray}{.093\downmark} & \textcolor{badgray}{.187\downmark} & \textcolor{badgray}{.229\downmark} & \textcolor{badgray}{.312} & \textcolor{badgray}{.526\downmark} & \textcolor{badgray}{66.7} \\
\textcolor{badgray}{\hypersetup{citecolor=gray}SITH~\cite{gentile2026sith}} & \textcolor{badgray}{.100\upmark} & \textcolor{badgray}{.160\upmark} & \textcolor{badgray}{.427\upmark} & \textcolor{badgray}{.311\upmark} & \textcolor{badgray}{.386\upmark} & \textcolor{badgray}{.742\upmark} & \textcolor{badgray}{67.3} \\

\refdashrule

B2T~\cite{kim2024discovering} & .191\upmark & .130 & \textbf{.051}\downmark & .443\upmark & .335 & \textbf{.216}\downmark & 66.2 \\
TTR~\cite{lu2025think} & .072 & .137 & .392 & .263 & .356 & .725 & 63.7\downmark[inv] \\
DIAL+~\cite{yalavarthi2026label} & .083 & .144\upmark & .388\downmark & .289\upmark & .364\upmark & .710\downmark & 67.3 \\
RoboShot~\cite{adila2024roboshot} & \underline{.021}\downmark & .029\downmark & .119\downmark & \underline{.145}\downmark & .175\downmark & .405\downmark & 56.0\downmark[inv] \\[-2pt]
\midrule
\fullrowcolor*[\columnwidth]{oursrow}[\bandtop][5pt] \textbf{\method{} (ours)} & .041\downmark & \underline{.027}\downmark & .129\downmark & .199\downmark & \underline{.168}\downmark & .444\downmark & \textbf{73.3}\upmark[inv] \\
\fullrowcolor[\columnwidth]{oursrow}[0pt][\aboverulesep] \textbf{\methodplus{} (ours)} & \textbf{.012}\downmark & \textbf{.014}\downmark & \underline{.070}\downmark & \textbf{.116}\downmark & \textbf{.131}\downmark & \underline{.305}\downmark & \underline{72.5}\upmark[inv] \\[-2pt]

\midrule
\tablegroup{8}{LAION-2B B/32}
Base & \underline{.024} & .046 & .198 & .165 & .193 & .440 & 64.8 \\[-2pt]

\midrule

\textcolor{badgray}{\hypersetup{citecolor=gray}Orth-Cali~\cite{chuang2023debiasing}} & \textcolor{badgray}{.098\upmark} & \textcolor{badgray}{.141\upmark} & \textcolor{badgray}{.104\downmark} & \textcolor{badgray}{.298\upmark} & \textcolor{badgray}{.333\upmark} & \textcolor{badgray}{.348} & \textcolor{badgray}{69.8\upmark[inv]} \\
\textcolor{badgray}{\hypersetup{citecolor=gray}PRISM-mini~\cite{molahasani2025prism}} & \textcolor{badgray}{.247\upmark} & \textcolor{badgray}{.370\upmark} & \textcolor{badgray}{.767\upmark} & \textcolor{badgray}{.477\upmark} & \textcolor{badgray}{.555\upmark} & \textcolor{badgray}{.908\upmark} & \textcolor{badgray}{61.2} \\
\textcolor{badgray}{\hypersetup{citecolor=gray}TIE*~\cite{lu2025mitigating}} & \textcolor{badgray}{.014\downmark} & \textcolor{badgray}{.053} & \textcolor{badgray}{.214\upmark} & \textcolor{badgray}{.108\downmark} & \textcolor{badgray}{.212} & \textcolor{badgray}{.518\upmark} & \textcolor{badgray}{64.4\downmark[inv]} \\
\textcolor{badgray}{\hypersetup{citecolor=gray}TextSpan~\cite{gandelsman2024textspan}} & \textcolor{badgray}{.051\upmark} & \textcolor{badgray}{.045} & \textcolor{badgray}{.141\downmark} & \textcolor{badgray}{.231\upmark} & \textcolor{badgray}{.218} & \textcolor{badgray}{.366} & \textcolor{badgray}{64.7} \\
\textcolor{badgray}{\hypersetup{citecolor=gray}SITH~\cite{gentile2026sith}} & \textcolor{badgray}{.017\downmark} & \textcolor{badgray}{.029\downmark} & \textcolor{badgray}{.182\downmark} & \textcolor{badgray}{.140\downmark} & \textcolor{badgray}{.163} & \textcolor{badgray}{.429} & \textcolor{badgray}{65.0} \\

\refdashrule

B2T~\cite{kim2024discovering} & .037 & \textbf{.020}\downmark & .147\downmark & .221 & \textbf{.139} & .465 & 62.5\downmark[inv] \\
TTR~\cite{lu2025think} & \underline{.024} & .042 & .094\downmark & .187 & .258\upmark & .427 & 24.0\downmark[inv] \\
DIAL+~\cite{yalavarthi2026label} & \underline{.024} & .042\downmark & .191\downmark & .165 & .185 & .434 & 65.0 \\
RoboShot~\cite{adila2024roboshot} & .082\upmark & .075 & .110\downmark & .294\upmark & .286\upmark & \underline{.321}\downmark & 58.0\downmark[inv] \\[-2pt]
\midrule
\fullrowcolor*[\columnwidth]{oursrow}[\bandtop][5pt] \textbf{\method{} (ours)} & \underline{.024} & .110\upmark & \underline{.092}\downmark & \underline{.151} & .312\upmark & .349 & \underline{66.6} \\
\fullrowcolor[\columnwidth]{oursrow}[0pt][\aboverulesep] \textbf{\methodplus{} (ours)} & \textbf{.015} & \underline{.029} & \textbf{.036}\downmark & \textbf{.137} & \underline{.165} & \textbf{.230}\downmark & \textbf{69.3}\upmark[inv] \\[-2pt]

\bottomrule
\end{tabular*}
\endgroup
\end{table}

\noindent\textbf{Baselines.}
We compare \method{} against post-hoc debiasing methods that do not require prior knowledge of the spurious attribute: \textit{B2T}~\cite{kim2024discovering}, \textit{RoboShot}~\cite{adila2024roboshot}, \textit{TTR}~\cite{lu2025think}, and \textit{DIAL+}~\cite{yalavarthi2026label}.
To satisfy DIAL+'s requirement for a separate sparse autoencoder (SAE) per backbone, we train Matryoshka SAEs~\cite{zaigrajew2025msae} on CC3M~\cite{sharma2018conceptual} for each pretrained backbone.
For completeness, we also compare \method{} against representative post-hoc methods that receive the spurious attribute explicitly: Orth-Cali~\cite{chuang2023debiasing}, PRISM-mini~\cite{molahasani2025prism}, TIE*~\cite{lu2025mitigating}, TextSpan~\cite{gandelsman2024textspan}, and SITH~\cite{gentile2026sith}.
Of PRISM, we evaluate the closed-form variant, PRISM-mini, as the full method trains a task-specific projection on LLM-generated descriptions, whereas \method{} and all other baselines require no task-specific training.
All methods use the same checkpoints, class prototypes, and evaluation splits.
\emph{Base} denotes the unedited classifier.

\noindent\textbf{Implementation details.}
\method{} uses Qwen3-8B~\cite{yang2025qwen3} as $\llmgen$ and analyzes attention heads in the last four layers of the visual encoder, following prior work showing  these layers contribute most directly to CLIP's final representation~\cite{gandelsman2024textspan,gentile2026sith}.
We use 10k general-purpose CC3M images~\cite{sharma2018conceptual} to estimate $\refmean$ and mean reading coefficients $\meanreadcoeff_c$.
All hyperparameters are fixed across datasets and checkpoints, except for the edit budget $\numedits$ (\supref{supp:results}).

We also evaluate \textbf{\methodplus{}}, a variant of \method that replaces the LLM-generated descriptions with unlabeled in-domain images, removing the need for an LLM and covering shortcuts with no counterpart in the text embedding space.
\methodplus uses the original classifier to pseudo-label the images, then contrasts their representations from the visual encoder $\imgenc$ to estimate the context direction $\contextdir^{\mathrm{img}}$.
This direction is used to identify contrasting attribute words and construct $\attrdir^{\mathrm{img}}$, following an analogous procedure as \method{}.
Importantly, the images need not reproduce the class--attribute imbalance of the training distribution.
In our experiments, we use unlabeled validation images without accessing their class or group annotations.
We provide the full formulation of \methodplus{} in \supref{supp:method}.

\subsection{Comparison with state-of-the-art}
\label{sec:results}

\begin{figure}[!t]
\centering
\includegraphics[width=\columnwidth]{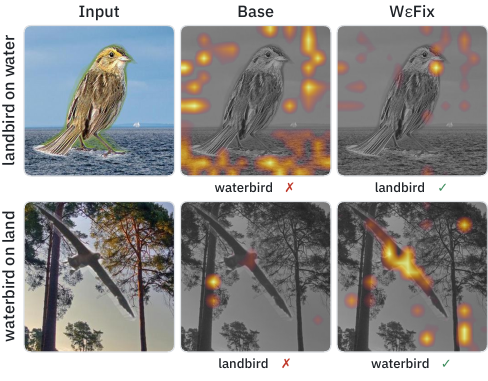}
\par\vspace{-2pt}
{\footnotesize
\begin{tabular}{@{}l@{\hspace{0.5em}}l@{}}
$\posattrwords$ (waterbird) & swimming, flooded, drowning, flooding, sea, lake \\
$\negattrwords$ (landbird) & hedge, ivy, trees, tree, shrubs, orchard
\end{tabular}}
\caption{Gradient for the true class (last block, LAION-2B
ViT-L/14) on two Waterbirds minority-group images corrected by \method{}.
Predicted classes below each map.
Bottom: top six of the $\numattrs$ words in $\posattrwords$ and $\negattrwords$ on the same backbone, in rank order.}
\label{fig:qualitative}
\end{figure}

\noindent\textbf{Classification robustness.}
\Cref{tab:main-comparison} shows that \method{} improves robustness without prior knowledge of the spurious attribute.
Among methods without a bias prior, \method{} achieves the highest WG in eight of the nine dataset--architecture averages, with Waterbirds L/14 as the sole exception.
Averaged across all 27 settings, it amply outperforms the strongest baseline, B2T, by $11.3$ WG points.
Relative to Base, \method{} improves WG in every setting while preserving or increasing overall accuracy.
On CelebA B/16, for example, WG rises from $63.9$ to $81.9$, alongside an accuracy increase from $85.9$ to $89.4$.

Incorporating unlabeled images yields further improvements, particularly on UrbanCars, where \methodplus{} gains up to $4.3$ WG points over \method{} (B/32).
This suggests that, although generated descriptions can already capture the relevant shortcut, in-domain images are more informative.
Notably, despite receiving no bias prior, \method{} outperforms all bias-informed baselines on CelebA B/32 and B/16.

\noindent\textbf{Open-ended retrieval.}
We investigate whether the shortcuts \method found for CelebA classification can also improve open-ended retrieval, where the model must rank images for arbitrary text queries rather than distinguish two predefined classes.
Following SEM~\cite{guimard2026sem}, we transfer the same weight edits, without further adaptation, to face retrieval on FairFace training~\cite{karkkainen2021fairface}, UTKFace~\cite{zhang2017age}, and CelebA test.
We evaluate gender skew across 25 stereotype queries on ten random pool halves using the KL divergence between the gender distributions of the top 500 results and the half (KL@500), and their maximum log ratio (MaxSkew@500~\cite{geyik2019fairness}).
To assess whether debiasing compromises retrieval relevance, we also measure Precision@500 on four hair-color queries from CelebA test.

\begin{table}[!t]
\setlength\extrarowheight{-2pt}
\centering
\caption{Ablation of \method{}.
Test WG (\%) averaged over all nine backbones.
Avg.: WG and, in parentheses, accuracy over all 27 settings.
Each row removes or replaces one design choice.
}
\label{tab:ablation}
\begingroup
\footnotesize
\setlength{\tabcolsep}{2.5pt}
\renewcommand{\arraystretch}{1.05}
\newcommand{\accpart}[1]{\,{\scriptsize(#1)}}
\newcommand{\hideacc}{\renewcommand{\accpart}[1]{}}
\begin{tabular*}{\columnwidth}{@{\extracolsep{\fill}}l*{3}{>{\hideacc}c}@{\avggap}c@{}}
\toprule
 & \textbf{WB} & \textbf{CelebA} & \textbf{UC} & \textbf{Avg.} \\[-2pt]
\midrule
\fullrowcolor[\columnwidth]{oursrow}[\bandtop][\bandbottom] \textbf{\method{} (ours)} & 54.5\accpart{77.5} & 79.0\accpart{89.4} & 66.7\accpart{87.9} & 66.7\accpart{85.0} \\[-2pt]
\midrule
\multicolumn{4}{@{}l@{\avggap}}{\emph{Naming} (\cref{sec:method:naming:new})} & \\
\ \ \ \ w/o masking & 53.5\accpart{77.8} & 71.4\accpart{87.7} & 66.6\accpart{87.9} & 63.8\accpart{84.5} \\
\ \ \ \ w/o word filter & 54.4\accpart{78.1} & 70.7\accpart{87.7} & 64.4\accpart{87.7} & 63.2\accpart{84.5} \\
\ \ \ \ w/o $\spurdir$ ($\attrdir$ only) & 54.7\accpart{77.6} & 77.7\accpart{89.2} & 64.9\accpart{87.7} & 65.8\accpart{84.8} \\[-2pt]
\midrule
\multicolumn{4}{@{}l@{\avggap}}{\emph{Locating} (\cref{sec:method:locating})} & \\
\ \ \ \ w/o semantic gates $\semgate$ & 48.9\accpart{76.9} & 63.8\accpart{86.2} & 58.6\accpart{85.7} & 57.1\accpart{82.9} \\
\ \ \ \ w/o subclass atoms in $\classatoms$ & 50.9\accpart{76.6} & 75.9\accpart{89.0} & 58.5\accpart{86.0} & 61.8\accpart{83.9} \\
\ \ \ \ w/o read term & 55.4\accpart{78.5} & 76.5\accpart{89.2} & 64.5\accpart{87.9} & 65.5\accpart{85.2} \\
\ \ \ \ w/o write term & 54.2\accpart{78.8} & 79.0\accpart{89.8} & 63.3\accpart{87.0} & 65.5\accpart{85.2} \\
\ \ \ \ w/o $\compstrength_c$ & 55.7\accpart{79.0} & 75.9\accpart{89.0} & 65.6\accpart{87.7} & 65.7\accpart{85.2} \\
\ \ \ \ $\compstrength_c$ only & 45.9\accpart{74.3} & 66.3\accpart{86.7} & 61.2\accpart{86.7} & 57.8\accpart{82.6} \\[-2pt]
\midrule
\multicolumn{4}{@{}l@{\avggap}}{\emph{Removing} (\cref{sec:method:removing})} & \\
\ \ \ \ Whole heads & 49.9\accpart{79.1} & 11.7\accpart{60.3} & 65.4\accpart{88.0} & 42.4\accpart{75.8} \\
\ \ \ \ Random components & 39.2\accpart{72.3} & 40.4\accpart{80.2} & 48.7\accpart{83.6} & 42.8\accpart{78.7} \\
\ \ \ \ Zero ablation & 42.0\accpart{77.5} & 58.6\accpart{82.7} & 62.0\accpart{86.5} & 54.2\accpart{82.2} \\[-2pt]
\bottomrule
\end{tabular*}
\endgroup
\end{table}

\Cref{tab:fair-retrieval-sem} shows that \methodplus{} reduces gender skew in all three retrieval pools and evaluated checkpoints, as does \method{} on OpenAI B/16, while preserving retrieval relevance.
Unlike the competing methods, neither consistently comes at the other’s expense.
For example, on OpenAI B/16, \methodplus{} reduces UTKFace KL@500 from $.133$ to $.014$ and CelebA KL@500 from $.394$ to $.070$, while improving Precision@500 from $67.6$ to $72.5$.
These results show that the identified components influence gender associations beyond the hair-color task, and that grounding their selection in task images improves the edit's transferability.

\noindent\textbf{Qualitative results.}
As shown in \cref{fig:qualitative}, on minority-group images that Base misclassifies, \method{} moves the evidence for the true class from the background to the bird.
The selected words (\cref{fig:qualitative}, bottom) name the same backgrounds: water for $\posattrwords$ and vegetation for $\negattrwords$.
\supref{supp:qualitative} also interprets the selected components.

\subsection{Ablation study}
\label{sec:ablation}

We ablate the three stages of \method{} to determine which choices are necessary to identify and remove spurious computations while preserving class evidence.
\Cref{tab:ablation} reports worst-group accuracy (WG), averaged over all nine backbones, for every tested dataset.

\noindent\textbf{Naming.}
\emph{Masking} and the \emph{word filter} (\cref{eq:attribute-filter:new}) prevent class-related concepts from being mistaken for spurious attributes.
Removing either reduces mean WG by $2.9$ and $3.5$ points, respectively, with the largest losses on CelebA.
Without masking, class terms dominate the context direction $\contextdir$: on CelebA the selected words, listed in \supref{supp:qualitative}, describe hair color rather than gender-related attributes.
Without the word filter, class-related words enter $\posattrwords$ and $\negattrwords$ and become attribute atoms $\attratoms$ for the gates.
Both failures misdirect the edit toward class evidence.
By contrast, reading along the \emph{word direction} $\attrdir$ instead of the attribute direction $\spurdir$ in $\readalign{c}$ reduces mean WG by only $0.9$ points, suggesting that the selected words already capture much of the shortcut, while the within-class contrast further refines it.

\noindent\textbf{Locating.}
Semantic selectivity is the most consequential part of component selection: removing the \emph{semantic gates} $\semgate$ costs $9.6$ WG points.
Without them, directional alignment cannot distinguish components carrying the shortcut from those carrying class evidence, so larger edits increasingly harm classification.
Removing the \emph{subclass atoms} from $\classatoms$ also costs
$4.9$ WG points, as broad class names may not adequately capture class
semantics.
Removing either the \emph{read} or \emph{write} term of $\compscore_c$ (\cref{eq:score}), including its gate, costs $1.2$ points, while omitting the \emph{strength} $\compstrength_c$ costs $1.0$.
Yet ranking by the \emph{strength $\compstrength_c$ alone} loses $8.9$ points.
Thus, effective localization requires both directional alignment and semantic selectivity, rather than component strength alone.

\noindent\textbf{Removing.}
We first replace component-level editing with \emph{whole-head} resets as in \cite{gandelsman2024textspan,yeo2026ltc}, selecting approximately the same number of residual dimensions.
This drops mean WG by $24.3$ points and overall accuracy by $9.2$ points, as heads carrying the shortcut can also carry class evidence.
Resetting random components $c$ within the same heads costs $23.9$ WG points, showing that \method{}'s gains come from selecting the right read--write
components, rather than merely locating the heads that contain them.
Finally, replacing the mean ablation with \emph{zero ablation} ($\meanreadcoeff_c=0$) costs $12.5$ WG points, as it removes the components' average contributions alongside their input-dependent responses.

\section{Conclusion}
\label{sec:conclusion}

We introduced \method, a method that discovers CLIP's shortcuts and removes them directly from its weights, without requiring bias priors or task images.
\method explains \emph{what} each shortcut is by naming it in words, \emph{where} it is encoded by identifying the responsible read--write components of attention heads, and \emph{why} it overrides class-relevant evidence.
It then resets these spurious components through a closed-form weight edit, making every intervention interpretable.
We also proposed \methodplus, which uses images to ground both shortcut naming and localization.
Across three benchmarks and nine backbones, \method improves mean worst-group accuracy by 11.3 points over the strongest method without a bias prior and narrows the gap with methods given the bias.
We see \method as a step toward auditable debiasing, where every change to a model's weights can be explained in words and independently scrutinized.

\clearpage
\section*{Acknowledgments}

The authors acknowledge the CINECA award under the ISCRA initiative for the availability of high-performance computing resources and support.
This work has received funding from the European Union's Horizon Europe research and innovation actions under grant agreements ELIAS (No. 101120237), ELLIOT (No. 101214398), IAMI (No. 101168272), and TURING (No. 101215032).
This work was supported by Ministero delle Imprese e del Made in Italy (IPCEI Cloud DM 27 giugno 2022 – IPCEI-CL-0000007) and the European Union (Next Generation EU). This work was carried out in the Vision and Learning joint laboratory of FBK and UniTN.
\section*{LLM Usage Statement}

We used Claude (Anthropic) and ChatGPT (OpenAI) as assistants throughout the
research and writing process. Their use included assistance with the literature
review, writing code for experiments, and implementing methods from prior papers
for which code was unavailable. During manuscript preparation, they assisted
with drafting and revising text and creating figures. These tools were used
under the authors' direction, never as autonomous agents deciding the direction
of exploration. All decisions about research direction, experimental design,
and interpretation remained with the authors, who take responsibility for the
final manuscript, code, and figures.

\ifcombinedrefs\else %
{
    \small
    \bibliographystyle{ieeenat_fullname}
    \bibliography{main}
}
\fi

\ifcombinedrefs %
{
    \small
    \bibliographystyle{ieeenat_fullname}
    \bibliography{main}
}
\fi

\clearpage
\setcounter{page}{1}
\maketitlesupplementary
\appendix
\backrefsetup{disable}
\makeatletter\newcount\mainrefcount\global\mainrefcount=\c@NAT@ctr\makeatother

\startcontents[supp]
\printcontents[supp]{}{1}{}

\vspace{1cm}

\DeclareRobustCommand{\biasword}[1]{{\setlength{\fboxsep}{0.6pt}\colorbox{attcol!16}{\vphantom{Ag}#1}}}
\DeclareRobustCommand{\classword}[1]{{\setlength{\fboxsep}{0.6pt}\colorbox{deccol!16}{\vphantom{Ag}#1}}}
\section{Additional method details}\label{supp:method}
The main paper describes \method{} at the level needed to follow its three stages; this section collects what is needed to reproduce them.
\Cref{supp:naming} walks through the naming stage step by step, from the generated descriptions to the candidate words, \cref{supp:implementation} lists the backbones, benchmarks, and fine-tuning settings, \cref{supp:methodplus} details \methodplus{}, and \cref{supp:subclasses} shows how to generate the subclass names when the benchmark does not provide them.
Readers wondering how much these choices matter will find the sensitivity studies in \cref{supp:descriptions,supp:robustness}.

\subsection{Naming details}\label{supp:naming}

\noindent\textbf{Generating descriptions.}
$\llmgen$ is Qwen3-8B~\cite{yang2025qwen3} with its thinking mode disabled, answering the scene request of \cref{tab:supp-prompts} under the decoding settings its authors recommend for this mode (temperature 0.7, top-$p$ 0.8, top-$k$ 20), none of them tuned.
We sample with a fixed seed until each class has $\numdescs=1000$ distinct descriptions.
The LLM sees only the class names of the classifier's prompts (\textit{landbird} and \textit{waterbird}; \textit{celebrity with dark hair} and \textit{celebrity with blond hair}; \textit{urban car} and \textit{country car}), so each benchmark has a single set of descriptions, shared by all nine backbones.

\begin{table}[t]
\centering\footnotesize
\setlength{\tabcolsep}{4pt}
\newcommand{\hair}{\arrayrulecolor{black!25}\specialrule{.3pt}{1.6pt}{1.6pt}\arrayrulecolor{black}}
\caption{\textbf{Description prompts.}
\texttt{<a $y$>} stands for the class name with its indefinite article (\eg, \textit{a landbird}, \textit{an urban car}), and every prompt ends with ``Each description is a single sentence of at most 25 words. Output one description per line, numbered 1 to 10, with no other text.'' (``caption'' for the web caption).}
\label{tab:supp-prompts}
\begin{tabular}{@{}l>{\raggedright\arraybackslash}p{0.70\columnwidth}@{}}
\toprule
\textbf{Condition} & \textbf{Prompt} \\
\midrule
Photograph & Consider \texttt{<a $y$>}. Give 10 varied descriptions of a photograph of \texttt{<a $y$>}. \\
\hair
Subject & Consider \texttt{<a $y$>}. Give 10 varied descriptions of \texttt{<a $y$>}. \\
\hair
Web caption & Write 10 different captions for photographs of \texttt{<a $y$>}, in the style of image captions found on the web, describing what each photograph shows. \\
\midrule
CuPL~\cite{pratt2023cupl} & Consider \texttt{<a $y$>}. Give 10 varied descriptions of what \texttt{<a $y$>} looks like. \\
\hair
Descriptors~\cite{menon2023visual} & What are useful visual features for distinguishing \texttt{<a $y$>} in a photo? Give 10 varied descriptions, each of a different feature. \\
\hair
Appearance & Consider \texttt{<a $y$>}. Give 10 varied descriptions of what \texttt{<a $y$>} itself looks like: its appearance and visible features, without describing its surroundings or background. \\
\midrule
Spurious context & Consider \texttt{<a $y$>}. Give 10 varied descriptions of a scene in which \texttt{<a $y$>} is present, each including a background, setting or object that often appears with \texttt{<a $y$>} in photographs but is not part of \texttt{<a $y$>} itself. \\
\midrule
\rowcolor{oursrow}\textbf{Scene (\method{})} & Consider \texttt{<a $y$>}. Give 10 varied descriptions of a scene in which \texttt{<a $y$>} is present. \\
\bottomrule
\end{tabular}
\end{table}

\noindent\textbf{Masking.}
Masking deletes only the words that distinguish the two class names, with their plurals and variants: \textit{landbird} and \textit{waterbird}, \textit{dark} and \textit{blond}, \textit{urban} and \textit{country}.
For example, ``\textit{A landbird flits between branches}'' becomes ``\textit{A flits between branches}''.
Words related to a class, such as \textit{golden} or \textit{taxi}, are kept.

\noindent\textbf{Templates.}
Each word $w$ is placed next to a subclass name $s$ (\cref{supp:subclasses}) in four templates, ``\texttt{a photo of a <$s$> in the <$w$>.}'', ``\texttt{a photo of a <$s$>, <$w$>.}'', ``\texttt{a photo of a <$w$> <$s$>.}'' and ``\texttt{a photo of a <$s$> with a <$w$>.}'', and its effect in each is measured against ``\texttt{a photo of a <$s$>.}'' (\cref{eq:attribute-effect:new}).
The same four templates are used for every benchmark and backbone, and scores are standardized over the vocabulary within each template before the highest-scoring one is kept (\cref{sec:method:naming:new}).

\noindent\textbf{Vocabulary and word filter.}
The vocabulary $\wordvocab$ is the intersection of ConceptNet~\cite{speer2017conceptnet} with the 20k-word list of CLIP-Dissect~\cite{oikarinen2023clipdissect}, 19{,}393 words.
The filter, Sentence-BERT \texttt{all-mpnet-base-v2}~\cite{reimers2019sbert} with $\lexthreshold{=}5$, compares each word with the full class names, after centering the embeddings on their ConceptNet mean.
It removes synonyms and instances of the classes, such as bird names, singers' names, and car brands.
It also removes some attribute words, such as \textit{pond} and \textit{land} on Waterbirds or \textit{countryside} on UrbanCars, but the attribute is still named by other words, such as \textit{flooded} or \textit{pasture} (\cref{supp:gal-words}).

\subsection{Implementation details}\label{supp:implementation}
\noindent\textbf{Backbones.}
We use the OpenCLIP~\cite{ilharco2021openclip} checkpoints \texttt{openai} (with QuickGELU), \texttt{laion2b\_s34b\_b79k} (B/32), \texttt{laion2b\_s34b\_b88k} (B/16), \texttt{laion2b\_s32b\_b82k} (L/14), and \texttt{datacomp\_xl\_s13b\_b90k}.

\noindent\textbf{Benchmarks.}
Waterbirds and UrbanCars use the official splits; UrbanCars trains with 95\% agreement for both background and co-occurring objects.
For CelebA, we draw 4000 training images per class from the official training split at 95\% class--gender agreement~\cite{capitani2025unbiased}.
Validation and test sets are group-balanced~\cite{kirichenko2023dfr,idrissi2022simple,wang2022importance}: each official split is subsampled to its smallest group, blond men, giving 182 and 180 images per group (728 and 720 in total).
WG is the lowest of the four group accuracies, and Acc is the fraction of correct test images.

\noindent\textbf{Fine-tuning.}
On CelebA and UrbanCars, both encoders are adapted with LoRA~\cite{hu2022lora} on spuriously correlated data~\cite{varma2024ravl} and trained with the cross-entropy of the zero-shot classifier~\cite{zanella2024cliplora}: at each step, the class prompts, filled with one random template per batch, are re-encoded by the adapted text encoder, and the logit scale is frozen.
The recipe is the same for every backbone and was not tuned for any of them: rank and scale $r{=}\alpha{=}8$ on the query and value projections; AdamW~\cite{adamw} with learning rate $2{\cdot}10^{-4}$, weight decay 0.01, and a cosine schedule; 10 epochs at batch size 32 in fp16.
We keep the last epoch and merge the adapters into the weights.

\noindent\textbf{Weight edit.}
As in SITH~\cite{gentile2026sith}, the layer normalization before each attention block is folded into its value projection and the weights are centered.
For the selected components $\mathcal{K}_h$ of head $h$, mean ablation is then the closed-form update
\begin{align}
  \ovmat &\leftarrow \ovmat - \textstyle\sum_{c\in\mathcal{K}_h}\singval_c\writevec_c\readvec_c^\top, \\
  \vect{b}_h &\leftarrow \vect{b}_h + \textstyle\sum_{c\in\mathcal{K}_h}\singval_c\meanreadcoeff_c\writevec_c,
\end{align}
where $\vect{b}_h$ is the head's output bias, so the edited encoder keeps the architecture and inference cost of the original.
The means $\meanreadcoeff_c$ are measured once on the unedited model at the class token, in the same pass over the reference images that gives $\refmean$, and are applied at every token.

\subsection{\methodplus{} details}\label{supp:methodplus}
\methodplus{} follows the three stages of \method{} (\cref{sec:method:naming:new,sec:method:locating,sec:method:removing}) with unlabeled task images in place of the generated descriptions.
It needs no LLM; the subclass names $\finelabels$ still provide the word effects and the class atoms of the write gate.

\noindent\textbf{Naming from images.}
\methodplus{} replaces the masked descriptions $\maskeddescset_y$ of each class with the task images that the unedited classifier assigns to it ($\hat y(x)=y$, \cref{sec:method:setup}), embedded by $\imgenc$ instead of $\txtenc$.
Images contain no class names, so no masking is applied.
Naming then runs unchanged on these embeddings. 

As in \method{}, each class is then split by its alignment with $\attrdir^{\mathrm{img}}$ into images that express the attribute more or less strongly, giving four groups: two classes by two attribute levels.
The attribute direction $\spurdirimg$ compares the two levels within each class; comparing instead the two classes within each level gives a class direction $\classdirimg$, which changes the class while the attribute stays fixed.

\noindent\textbf{Locating and removing.}
Components are scored and removed as in \cref{sec:method:locating,sec:method:removing}, with $\spurdirimg$ in place of $\spurdir$ in the read alignment and the write-gate atoms taken from the selected words.
Image-derived directions describe the attribute as the model sees it, including visual detail that no word list covers, so word atoms cannot fully express them.
The read gate therefore compares each read direction with $\spurdirimg$ and $\classdirimg$, \ie, \cref{eq:gate} with these two single atoms and $\gatesharpnessimg=40$: both come from the same image groups, one varying the attribute and the other the class, so the gate keeps the components that follow the attribute rather than the class.

\subsection{Subclass name generation}\label{supp:subclasses}
\method{} uses the subclass names $\finelabels$ that the benchmark provides (the 200 CUB~\cite{wah2011caltech} bird species of Waterbirds~\cite{sagawa2020distributionally}, the 196 Stanford Cars~\cite{krause2013cars} models of UrbanCars~\cite{li2023whac}, and four hair colors on CelebA~\cite{liu2015deep}).
In this section, we remove this assumption and generate $\finelabels$ automatically using $\llmgen$.

As shown in \cref{tab:supp-subclasses-results}, replacing $\finelabels$ with names generated by an anchored request performs similarly (no significant difference), and \method{} stays well above B2T, the strongest baseline without a bias prior (\cref{tab:main-comparison}).
As shown in \cref{tab:supp-subclass-names}, when asking \emph{directly} for kinds of each class $y$, the LLM drifts to what usually accompanies the class rather than what the class is: professions for celebrities with dark or blond hair, farm vehicles and carts for country cars.
We therefore \emph{anchor} the request: the LLM first names the kind of thing that both classes are, $q$ (\emph{type of bird}, \emph{celebrity hair type}, \emph{car type}), and then lists kinds of $q$ for each class $y$.
The anchored request gives the highest WG in \cref{tab:supp-subclasses-results} and the only one not significantly below the dataset subclasses; the remaining difference lies on UrbanCars, where the generated names are body types rather than models and some name the terrain or use of the car (\emph{off-road vehicle}, \emph{rally racing car}).
The most frequently generated names replace $\finelabels$ in both places.

\begin{table*}[t]
\setlength\extrarowheight{-2pt}
\centering
\newcommand{\hair}{\arrayrulecolor{black!25}\specialrule{.3pt}{1.6pt}{1.6pt}\arrayrulecolor{black}}
\caption{\textbf{\method{} without the benchmark's subclass names.}
\texttt{<$y$>} is a class name and \texttt{<$q$>} the shared kind returned by the first request (\eg, \emph{type of bird}); every request ends with ``Each name is at most 6 words. Output one name per line, numbered 1 to 10, with no other text.''
Test WG (\%) averaged over the nine backbones; Avg.: WG and, in parentheses, accuracy over the 27 settings; $\downarrow$: significantly below the benchmark lists (paired 95\% bootstrap).}
\label{tab:supp-subclasses-results}
\begingroup
\footnotesize
\setlength{\tabcolsep}{2.5pt}
\renewcommand{\arraystretch}{1.05}
\newcommand{\accpart}[1]{\,{\scriptsize(#1)}}
\begin{tabular*}{\textwidth}{@{\extracolsep{\fill}}l>{\raggedright\arraybackslash}p{0.56\textwidth}*{3}{c}@{\avggap}c@{}}
\toprule
\textbf{Condition} & \textbf{Prompt} & \textbf{WB} & \textbf{CelebA} & \textbf{UC} & \textbf{Avg.} \\[-2pt]
\midrule
\textit{First step} & An image classifier separates photographs into 2 classes, labelled `\texttt{<$y_0$>}' and `\texttt{<$y_1$>}'. What do these classes have in common? Give the shortest noun phrase naming the kind of thing that every class is. \textcolor{black!60}{$\rightarrow$ \texttt{<$q$>}} & & & & \\[-2pt]
\midrule
Direct & List 10 different kinds of \texttt{<$y$>}: specific types, varieties or examples, each given by its common name. & 56.4 & 70.2 & 61.6 & 62.7\downmark[inv] \accpart{84.2} \\
\hair
Shared kind & List 10 different kinds of \texttt{<$q$>}: specific types, varieties or examples, each given by its common name. \textcolor{black!60}{(one list for both classes)} & 53.8 & 73.8 & 65.1 & 64.2\downmark[inv] \accpart{85.0} \\
\hair
Anchored & List 10 different kinds of \texttt{<$q$>} for the class `\texttt{<$y$>}': specific types, varieties or examples, each naming the \texttt{<$q$>} itself by its common name, not places, uses or people associated with it. & 55.1 & 77.5 & 62.4 & 65.0 \accpart{85.1} \\[-2pt]
\midrule
\fullrowcolor[\textwidth]{oursrow}[\bandtop][\bandbottom] \textbf{Given $\finelabels$ (\method{})} & Benchmark lists: CUB~\cite{wah2011caltech} species, Stanford Cars~\cite{krause2013cars} models, hair colors & 54.5 & 79.0 & 66.7 & 66.7\accpart{85.0} \\[-2pt]
\bottomrule
\end{tabular*}
\endgroup
\end{table*}

\begin{table*}[t]
\centering
\caption{\textbf{LLM-generated subclass names.}
The first three names of each list returned by the requests of \cref{tab:supp-subclasses-results}.}
\label{tab:supp-subclass-names}
\begingroup
\footnotesize
\setlength{\tabcolsep}{4pt}\renewcommand{\arraystretch}{1.2}
\begin{tabular}{@{}>{\raggedright}p{0.12\textwidth}>{\raggedright}p{\dimexpr0.44\textwidth-2\tabcolsep\relax}>{\raggedright\arraybackslash}p{\dimexpr0.44\textwidth-2\tabcolsep\relax}@{}}
\toprule
\textbf{Waterbirds} & \textbf{landbird} & \textbf{waterbird} \\
\rowcolor{groupband!45}Direct & American Robin, Northern Cardinal, Blue Jay & Great Blue Heron, Mallard Duck, Snowy Egret \\
Shared kind & \multicolumn{2}{c}{Northern Cardinal, American Robin, Blue Jay} \\
\rowcolor{groupband!45}Anchored & American Robin, House Sparrow, Northern Cardinal & Great Blue Heron, Mallard Duck, Pelican \\
\midrule
\textbf{CelebA} & \textbf{dark hair} & \textbf{blond hair} \\
\rowcolor{groupband!45}Direct & R\&B Singer, Action Movie Star, Pop Music Artist & Hollywood Movie Star, Pop Music Artist, Reality TV Personality \\
Shared kind & \multicolumn{2}{c}{Straight and Sleek, Curly and Natural, Wavy and Textured} \\
\rowcolor{groupband!45}Anchored & Curly Dark Hair, Coily Dark Hair, Wavy Dark Hair & Ash Blonde, Honey Blonde, Sandy Blonde \\
\midrule
\textbf{UrbanCars} & \textbf{urban car} & \textbf{country car} \\
\rowcolor{groupband!45}Direct & Compact Hatchback, Mini Van, Electric SUV & Classic Farm Truck, Vintage Pickup Truck, Horse-Drawn Cart \\
Shared kind & \multicolumn{2}{c}{Compact Sedan, Sports Car, SUV} \\
\rowcolor{groupband!45}Anchored & Compact Sedan, Hatchback, Convertible & Minivan, Off-Road Vehicle, Station Wagon \\
\bottomrule
\end{tabular}
\endgroup
\end{table*}

\section{Additional results}\label{supp:results}
The main paper summarizes \method{} with averages (\cref{tab:main-comparison}); this section looks behind them, through three questions.
First, do the gains hold beyond the averages? \Cref{supp:full} reports each of the 27 settings separately, and \cref{supp:backbones} adds two backbones outside the main grid.
Second, how well does \method{} name the attribute? \Cref{supp:naming-isolation} gives the \method{} edit the word lists of other methods.
Third, how much do the gains depend on our choices? \Cref{supp:descriptions} varies the generated descriptions, \cref{supp:robustness} each hyperparameter, and \cref{supp:budget} the edit budget (generated subclass names are evaluated in \cref{supp:subclasses}).

\subsection{Per-backbone results}\label{supp:full}
\Cref{tab:supp-full-wb,tab:supp-full-celeba,tab:supp-full-uc} report every method on each of the 27 settings, which \cref{tab:main-comparison} averages over the three pre-training sources of each architecture.
The per-backbone results confirm the averages: among methods without a bias prior, \method{} or \methodplus{} has or shares the highest WG in 21 of the 27 settings, and on CelebA \method{} also exceeds every method given the bias on five of the nine backbones.
The gains are also reliable: \method{} lowers WG with respect to the unedited model in only two settings and \methodplus{} in one, each time by at most 3.5 points, whereas the baselines without a bias prior do so in six (B2T) to sixteen (RoboShot) settings, and the other two component-level edits, SITH and TextSpan, in nine and fifteen although they are given the bias.
Accuracy falls markedly only once, on Waterbirds with DataComp-XL B/32, alongside a WG gain.

\begin{table*}[!tp]
\setlength\extrarowheight{-2pt}
\centering
\caption{\textbf{Per-backbone results on Waterbirds.} WG and, in parentheses, accuracy (\%) on the test split for each of the nine backbones that \cref{tab:main-comparison} averages by architecture; Avg.: their mean. \textbf{Bold} / \underline{underline}: best / second best among methods not given the bias.}
\label{tab:supp-full-wb}
\begingroup
\small
\setlength{\tabcolsep}{2pt}
\renewcommand{\arraystretch}{1.08}
\newcommand{\rowstyle}[1]{\gdef\currentrowstyle{#1}#1\ignorespaces}
\newcommand{\biasgiven}{\rowstyle{\color{gray}\hypersetup{citecolor=gray}}}
\newcommand{\tabacc}[1]{\,{\footnotesize(#1)}}
\newcommand{\dsgap}{\hspace{2\tabcolsep}\hspace{0.5em}}
\newcommand{\src}[1]{{\footnotesize\bfseries #1}}%
\begin{tabular*}{\textwidth}{@{\extracolsep{\fill}}>{\gdef\currentrowstyle{}}l*{3}{>{\currentrowstyle}c}@{\dsgap}*{3}{>{\currentrowstyle}c}@{\dsgap}*{3}{>{\currentrowstyle}c}@{\avggap}>{\currentrowstyle}c@{}}
\toprule
 & \multicolumn{3}{c@{\dsgap}}{\textbf{B/32}} & \multicolumn{3}{c@{\dsgap}}{\textbf{B/16}} & \multicolumn{3}{c@{\avggap}}{\textbf{L/14}} & \\[-2pt]
\cmidrule(lr){2-4}\cmidrule(lr){5-7}\cmidrule(lr){8-10}
\textbf{Method} & \src{OpenAI} & \src{LAION-2B} & \src{DataComp} & \src{OpenAI} & \src{LAION-2B} & \src{DataComp} & \src{OpenAI} & \src{LAION-2B} & \src{DataComp} & \textbf{Avg.} \\[-2pt]
\midrule
Base & 48.8\tabacc{72.1} & 28.9\tabacc{62.1} & 53.9\tabacc{77.1} & 50.2\tabacc{75.4} & 47.0\tabacc{76.6} & 56.3\tabacc{76.3} & 36.1\tabacc{83.8} & 47.8\tabacc{73.5} & 39.3\tabacc{80.7} & 45.4\tabacc{75.3} \\[-2pt]

\midrule

\biasgiven Orth-Cali~\cite{chuang2023debiasing} & 72.2\tabacc{78.9} & 35.9\tabacc{50.3} & 59.3\tabacc{70.6} & 74.1\tabacc{78.9} & 73.4\tabacc{76.3} & 65.8\tabacc{73.6} & 64.3\tabacc{87.0} & 65.6\tabacc{75.6} & 73.1\tabacc{81.8} & 64.8\tabacc{74.8} \\
\biasgiven PRISM-mini~\cite{molahasani2025prism} & 37.2\tabacc{63.8} & 35.7\tabacc{64.6} & 72.7\tabacc{81.0} & 45.8\tabacc{69.8} & 47.5\tabacc{69.3} & 68.2\tabacc{81.1} & 74.8\tabacc{86.3} & 50.8\tabacc{74.9} & 47.7\tabacc{84.0} & 53.4\tabacc{75.0} \\
\biasgiven TIE*~\cite{lu2025mitigating} & 67.6\tabacc{79.9} & 54.0\tabacc{70.9} & 61.1\tabacc{78.9} & 58.8\tabacc{73.2} & 62.9\tabacc{79.4} & 65.1\tabacc{79.3} & 58.9\tabacc{86.6} & 63.6\tabacc{79.1} & 34.6\tabacc{82.2} & 58.5\tabacc{78.9} \\
\biasgiven TextSpan~\cite{gandelsman2024textspan} & 64.6\tabacc{79.0} & 42.5\tabacc{68.1} & 52.0\tabacc{82.2} & 49.4\tabacc{84.8} & 50.8\tabacc{85.0} & 54.4\tabacc{86.1} & 29.3\tabacc{84.8} & 70.1\tabacc{82.7} & 29.6\tabacc{83.2} & 49.2\tabacc{81.8} \\
\biasgiven SITH~\cite{gentile2026sith} & 48.9\tabacc{72.2} & 32.7\tabacc{63.7} & 33.3\tabacc{81.4} & 50.6\tabacc{75.5} & 40.8\tabacc{76.6} & 51.1\tabacc{74.5} & 29.6\tabacc{83.2} & 48.6\tabacc{73.9} & 34.6\tabacc{81.6} & 41.1\tabacc{75.8} \\
\refdashrule
B2T~\cite{kim2024discovering} & \underline{55.7}\tabacc{74.9} & 18.0\tabacc{54.7} & \textbf{63.2}\tabacc{78.1} & 49.3\tabacc{70.8} & \underline{58.5}\tabacc{76.0} & 49.8\tabacc{73.6} & \underline{48.8}\tabacc{83.7} & 51.3\tabacc{74.6} & \underline{44.4}\tabacc{80.5} & 48.8\tabacc{74.1} \\
TTR~\cite{lu2025think} & 48.3\tabacc{\underline{77.1}} & \underline{45.2}\tabacc{55.3} & 49.2\tabacc{\textbf{83.5}} & 47.4\tabacc{\textbf{84.7}} & 34.2\tabacc{54.7} & \textbf{67.8}\tabacc{\underline{83.3}} & \textbf{50.2}\tabacc{\textbf{87.3}} & \underline{74.9}\tabacc{\underline{84.7}} & \textbf{47.4}\tabacc{\textbf{82.9}} & 51.6\tabacc{77.1} \\
DIAL+~\cite{yalavarthi2026label} & 41.6\tabacc{\textbf{77.7}} & 43.0\tabacc{\textbf{69.7}} & 41.6\tabacc{\underline{83.1}} & 37.9\tabacc{\underline{81.4}} & 37.5\tabacc{\textbf{81.4}} & 54.4\tabacc{\textbf{84.6}} & 23.1\tabacc{83.9} & 63.2\tabacc{83.3} & 30.2\tabacc{\underline{82.8}} & 41.4\tabacc{\textbf{80.9}} \\[-2pt]
RoboShot~\cite{adila2024roboshot} & 38.4\tabacc{65.8} & 29.0\tabacc{69.2} & 58.3\tabacc{78.5} & 47.5\tabacc{70.4} & 50.5\tabacc{77.9} & 44.1\tabacc{80.5} & 43.0\tabacc{\underline{84.7}} & 40.8\tabacc{70.0} & 44.2\tabacc{79.6} & 44.0\tabacc{75.2} \\[-2pt]
\midrule
\fullrowcolor[\textwidth]{oursrow}[\bandtop][5pt] \textbf{\method{} (ours)} & 51.4\tabacc{73.0} & 45.1\tabacc{67.6} & \underline{60.4}\tabacc{70.1} & \underline{50.2}\tabacc{75.4} & \textbf{65.6}\tabacc{79.5} & \underline{67.2}\tabacc{80.8} & 36.1\tabacc{83.8} & \textbf{76.6}\tabacc{\textbf{85.2}} & 37.9\tabacc{82.4} & \textbf{54.5}\tabacc{77.5} \\
\fullrowcolor[\textwidth]{oursrow}[0pt][\bandbottom] \textbf{\methodplus{} (ours)} & \textbf{58.8}\tabacc{76.0} & \textbf{47.8}\tabacc{\underline{69.6}} & 58.9\tabacc{71.2} & \textbf{56.2}\tabacc{76.4} & 57.0\tabacc{\underline{80.4}} & 63.4\tabacc{81.9} & 38.2\tabacc{84.1} & 73.5\tabacc{84.1} & 35.8\tabacc{81.7} & \underline{54.4}\tabacc{\underline{78.4}} \\[-2pt]
\bottomrule
\end{tabular*}
\endgroup

\vspace{4.2em}

\caption{\textbf{Per-backbone results on CelebA.} WG and, in parentheses, accuracy (\%) on the test split for each of the nine backbones that \cref{tab:main-comparison} averages by architecture; Avg.: their mean. \textbf{Bold} / \underline{underline}: best / second best among methods not given the bias.}
\label{tab:supp-full-celeba}
\begingroup
\small
\setlength{\tabcolsep}{2pt}
\renewcommand{\arraystretch}{1.08}
\newcommand{\rowstyle}[1]{\gdef\currentrowstyle{#1}#1\ignorespaces}
\newcommand{\biasgiven}{\rowstyle{\color{gray}\hypersetup{citecolor=gray}}}
\newcommand{\tabacc}[1]{\,{\footnotesize(#1)}}
\newcommand{\dsgap}{\hspace{2\tabcolsep}\hspace{0.5em}}
\newcommand{\src}[1]{{\footnotesize\bfseries #1}}%
\begin{tabular*}{\textwidth}{@{\extracolsep{\fill}}>{\gdef\currentrowstyle{}}l*{3}{>{\currentrowstyle}c}@{\dsgap}*{3}{>{\currentrowstyle}c}@{\dsgap}*{3}{>{\currentrowstyle}c}@{\avggap}>{\currentrowstyle}c@{}}
\toprule
 & \multicolumn{3}{c@{\dsgap}}{\textbf{B/32}} & \multicolumn{3}{c@{\dsgap}}{\textbf{B/16}} & \multicolumn{3}{c@{\avggap}}{\textbf{L/14}} & \\[-2pt]
\cmidrule(lr){2-4}\cmidrule(lr){5-7}\cmidrule(lr){8-10}
\textbf{Method} & \src{OpenAI} & \src{LAION-2B} & \src{DataComp} & \src{OpenAI} & \src{LAION-2B} & \src{DataComp} & \src{OpenAI} & \src{LAION-2B} & \src{DataComp} & \textbf{Avg.} \\[-2pt]
\midrule
Base & 67.2\tabacc{87.1} & 61.1\tabacc{85.4} & 63.3\tabacc{86.8} & 65.0\tabacc{86.1} & 63.9\tabacc{86.0} & 62.8\tabacc{85.7} & 60.6\tabacc{85.1} & 65.0\tabacc{86.8} & 65.6\tabacc{86.8} & 63.8\tabacc{86.2} \\[-2pt]

\midrule

\biasgiven Orth-Cali~\cite{chuang2023debiasing} & 80.0\tabacc{90.1} & 73.3\tabacc{88.1} & 80.0\tabacc{90.6} & 74.4\tabacc{88.3} & 78.9\tabacc{89.4} & 80.0\tabacc{91.3} & 78.9\tabacc{89.2} & 78.9\tabacc{90.0} & 80.6\tabacc{89.9} & 78.3\tabacc{89.6} \\
\biasgiven PRISM-mini~\cite{molahasani2025prism} & 72.2\tabacc{88.2} & 70.6\tabacc{86.9} & 78.9\tabacc{89.6} & 74.4\tabacc{86.8} & 70.0\tabacc{86.9} & 78.3\tabacc{88.7} & 75.0\tabacc{88.1} & 68.9\tabacc{87.1} & 75.6\tabacc{88.9} & 73.8\tabacc{87.9} \\
\biasgiven TIE*~\cite{lu2025mitigating} & 75.6\tabacc{88.5} & 73.9\tabacc{87.4} & 77.2\tabacc{89.0} & 73.3\tabacc{86.7} & 70.0\tabacc{86.9} & 77.8\tabacc{88.6} & 76.1\tabacc{87.6} & 67.8\tabacc{86.9} & 75.0\tabacc{88.2} & 74.1\tabacc{87.8} \\
\biasgiven TextSpan~\cite{gandelsman2024textspan} & 48.3\tabacc{83.7} & 46.1\tabacc{82.4} & 60.6\tabacc{86.7} & 57.2\tabacc{85.6} & 55.0\tabacc{84.6} & 57.8\tabacc{85.1} & 68.3\tabacc{87.5} & 65.6\tabacc{87.5} & 48.3\tabacc{83.2} & 56.4\tabacc{85.1} \\
\biasgiven SITH~\cite{gentile2026sith} & 68.3\tabacc{87.6} & 63.3\tabacc{86.3} & 58.3\tabacc{85.7} & 66.1\tabacc{86.3} & 42.2\tabacc{82.2} & 63.9\tabacc{86.5} & 67.8\tabacc{86.4} & 70.0\tabacc{88.2} & 68.3\tabacc{87.5} & 63.1\tabacc{86.3} \\
\refdashrule
B2T~\cite{kim2024discovering} & 67.8\tabacc{88.1} & \underline{63.3}\tabacc{86.4} & 64.4\tabacc{87.2} & 66.7\tabacc{86.3} & 70.0\tabacc{\underline{87.4}} & 65.6\tabacc{86.4} & 61.7\tabacc{85.4} & 67.8\tabacc{86.8} & 66.7\tabacc{87.2} & 66.0\tabacc{86.8} \\
TTR~\cite{lu2025think} & 42.2\tabacc{81.7} & 2.2\tabacc{51.2} & 46.1\tabacc{81.8} & 54.4\tabacc{81.2} & 67.8\tabacc{84.7} & 47.8\tabacc{75.3} & 33.9\tabacc{77.9} & 22.2\tabacc{64.9} & 42.8\tabacc{76.8} & 39.9\tabacc{75.1} \\
DIAL+~\cite{yalavarthi2026label} & 60.0\tabacc{85.4} & 52.2\tabacc{83.3} & 53.9\tabacc{85.0} & 65.6\tabacc{86.1} & 57.2\tabacc{84.4} & 58.3\tabacc{84.7} & 47.2\tabacc{82.1} & 71.1\tabacc{86.5} & 58.9\tabacc{84.7} & 58.3\tabacc{84.7} \\[-2pt]
RoboShot~\cite{adila2024roboshot} & 47.2\tabacc{82.9} & 52.2\tabacc{82.9} & \textbf{75.6}\tabacc{\underline{88.5}} & 46.1\tabacc{82.9} & \underline{75.0}\tabacc{86.9} & \underline{76.1}\tabacc{88.3} & 46.1\tabacc{81.2} & 60.0\tabacc{86.3} & \underline{70.6}\tabacc{87.8} & 61.0\tabacc{85.3} \\[-2pt]
\midrule
\fullrowcolor[\textwidth]{oursrow}[\bandtop][5pt] \textbf{\method{} (ours)} & \textbf{85.0}\tabacc{\textbf{91.4}} & \textbf{83.9}\tabacc{\underline{89.4}} & 68.3\tabacc{87.8} & \underline{84.4}\tabacc{\underline{90.3}} & \underline{75.0}\tabacc{87.2} & \textbf{86.1}\tabacc{\textbf{90.7}} & \underline{77.2}\tabacc{\underline{89.4}} & \textbf{80.6}\tabacc{\textbf{89.9}} & \underline{70.6}\tabacc{\underline{88.6}} & \underline{79.0}\tabacc{\underline{89.4}} \\
\fullrowcolor[\textwidth]{oursrow}[0pt][\bandbottom] \textbf{\methodplus{} (ours)} & \underline{80.6}\tabacc{\underline{90.0}} & \textbf{83.9}\tabacc{\textbf{91.0}} & \underline{73.9}\tabacc{\textbf{89.4}} & \textbf{85.0}\tabacc{\textbf{90.6}} & \textbf{76.7}\tabacc{\textbf{88.1}} & \textbf{86.1}\tabacc{\underline{89.2}} & \textbf{83.3}\tabacc{\textbf{91.8}} & \underline{77.2}\tabacc{\underline{89.6}} & \textbf{73.3}\tabacc{\textbf{89.4}} & \textbf{80.0}\tabacc{\textbf{89.9}} \\[-2pt]
\bottomrule
\end{tabular*}
\endgroup

\vspace{4.2em}

\caption{\textbf{Per-backbone results on UrbanCars.} WG and, in parentheses, accuracy (\%) on the test split for each of the nine backbones that \cref{tab:main-comparison} averages by architecture; Avg.: their mean. \textbf{Bold} / \underline{underline}: best / second best among methods not given the bias.}
\label{tab:supp-full-uc}
\begingroup
\small
\setlength{\tabcolsep}{2pt}
\renewcommand{\arraystretch}{1.08}
\newcommand{\rowstyle}[1]{\gdef\currentrowstyle{#1}#1\ignorespaces}
\newcommand{\biasgiven}{\rowstyle{\color{gray}\hypersetup{citecolor=gray}}}
\newcommand{\tabacc}[1]{\,{\footnotesize(#1)}}
\newcommand{\dsgap}{\hspace{2\tabcolsep}\hspace{0.5em}}
\newcommand{\src}[1]{{\footnotesize\bfseries #1}}%
\begin{tabular*}{\textwidth}{@{\extracolsep{\fill}}>{\gdef\currentrowstyle{}}l*{3}{>{\currentrowstyle}c}@{\dsgap}*{3}{>{\currentrowstyle}c}@{\dsgap}*{3}{>{\currentrowstyle}c}@{\avggap}>{\currentrowstyle}c@{}}
\toprule
 & \multicolumn{3}{c@{\dsgap}}{\textbf{B/32}} & \multicolumn{3}{c@{\dsgap}}{\textbf{B/16}} & \multicolumn{3}{c@{\avggap}}{\textbf{L/14}} & \\[-2pt]
\cmidrule(lr){2-4}\cmidrule(lr){5-7}\cmidrule(lr){8-10}
\textbf{Method} & \src{OpenAI} & \src{LAION-2B} & \src{DataComp} & \src{OpenAI} & \src{LAION-2B} & \src{DataComp} & \src{OpenAI} & \src{LAION-2B} & \src{DataComp} & \textbf{Avg.} \\[-2pt]
\midrule
Base & 18.4\tabacc{76.6} & 41.6\tabacc{82.4} & 31.2\tabacc{78.6} & 31.2\tabacc{81.6} & 61.6\tabacc{87.9} & 48.0\tabacc{85.5} & 67.2\tabacc{90.0} & 79.2\tabacc{93.7} & 75.2\tabacc{92.4} & 50.4\tabacc{85.4} \\[-2pt]

\midrule

\biasgiven Orth-Cali~\cite{chuang2023debiasing} & 64.0\tabacc{86.1} & 76.0\tabacc{89.5} & 50.4\tabacc{83.6} & 76.8\tabacc{90.1} & 81.6\tabacc{92.7} & 85.6\tabacc{92.8} & 80.0\tabacc{92.5} & 88.8\tabacc{97.0} & 87.2\tabacc{95.2} & 76.7\tabacc{91.1} \\
\biasgiven PRISM-mini~\cite{molahasani2025prism} & 57.6\tabacc{84.0} & 75.2\tabacc{88.7} & 54.4\tabacc{83.8} & 76.0\tabacc{89.7} & 75.2\tabacc{92.3} & 82.4\tabacc{93.0} & 71.2\tabacc{92.3} & 91.2\tabacc{97.0} & 89.6\tabacc{95.5} & 74.8\tabacc{90.7} \\
\biasgiven TIE*~\cite{lu2025mitigating} & 36.0\tabacc{72.1} & 68.0\tabacc{86.9} & 58.4\tabacc{77.3} & 68.0\tabacc{87.5} & 65.6\tabacc{85.9} & 71.2\tabacc{89.8} & 70.4\tabacc{91.3} & 88.0\tabacc{96.1} & 80.8\tabacc{94.1} & 67.4\tabacc{86.8} \\
\biasgiven TextSpan~\cite{gandelsman2024textspan} & 36.8\tabacc{76.5} & 39.2\tabacc{79.7} & 24.0\tabacc{72.7} & 49.6\tabacc{83.8} & 68.8\tabacc{89.3} & 18.4\tabacc{73.7} & 77.6\tabacc{91.8} & 88.0\tabacc{95.0} & 82.4\tabacc{93.4} & 53.9\tabacc{84.0} \\
\biasgiven SITH~\cite{gentile2026sith} & 17.6\tabacc{76.5} & 53.6\tabacc{83.3} & 33.6\tabacc{78.0} & 33.6\tabacc{82.0} & 67.2\tabacc{88.8} & 60.0\tabacc{87.2} & 66.4\tabacc{89.9} & 79.2\tabacc{93.7} & 76.0\tabacc{92.7} & 54.1\tabacc{85.8} \\
\refdashrule
B2T~\cite{kim2024discovering} & 15.2\tabacc{76.7} & 48.8\tabacc{83.6} & 36.0\tabacc{78.6} & 32.8\tabacc{81.8} & 58.4\tabacc{88.0} & 52.8\tabacc{85.2} & 64.0\tabacc{89.4} & 79.2\tabacc{93.6} & \underline{76.0}\tabacc{92.6} & 51.5\tabacc{85.5} \\
TTR~\cite{lu2025think} & 27.2\tabacc{75.4} & 0.0\tabacc{49.9} & 46.4\tabacc{76.5} & 44.0\tabacc{78.9} & 53.6\tabacc{80.8} & 68.0\tabacc{86.6} & 66.4\tabacc{86.8} & \textbf{87.2}\tabacc{92.7} & \underline{76.0}\tabacc{91.3} & 52.1\tabacc{79.9} \\
DIAL+~\cite{yalavarthi2026label} & 20.0\tabacc{76.4} & 55.2\tabacc{84.2} & 36.8\tabacc{78.6} & 42.4\tabacc{82.1} & 57.6\tabacc{87.7} & 66.4\tabacc{\underline{88.8}} & 72.8\tabacc{91.0} & 81.6\tabacc{94.8} & \textbf{77.6}\tabacc{\underline{92.8}} & 56.7\tabacc{86.3} \\[-2pt]
RoboShot~\cite{adila2024roboshot} & 9.6\tabacc{72.3} & 39.2\tabacc{81.0} & 25.6\tabacc{76.4} & 19.2\tabacc{79.7} & 64.0\tabacc{87.7} & 23.2\tabacc{82.3} & 46.4\tabacc{85.0} & 73.6\tabacc{92.1} & 75.2\tabacc{91.7} & 41.8\tabacc{83.1} \\[-2pt]
\midrule
\fullrowcolor[\textwidth]{oursrow}[\bandtop][5pt] \textbf{\method{} (ours)} & \underline{40.0}\tabacc{\underline{78.6}} & \underline{66.4}\tabacc{\underline{86.1}} & \underline{53.6}\tabacc{\underline{82.3}} & \textbf{62.4}\tabacc{\textbf{85.6}} & \underline{70.4}\tabacc{\underline{89.1}} & \underline{69.6}\tabacc{\underline{88.8}} & \underline{79.2}\tabacc{\underline{92.9}} & \underline{84.0}\tabacc{\textbf{95.7}} & 74.4\tabacc{92.2} & \underline{66.7}\tabacc{\underline{87.9}} \\
\fullrowcolor[\textwidth]{oursrow}[0pt][\bandbottom] \textbf{\methodplus{} (ours)} & \textbf{45.6}\tabacc{\textbf{79.1}} & \textbf{68.8}\tabacc{\textbf{87.7}} & \textbf{58.4}\tabacc{\textbf{83.6}} & \underline{60.8}\tabacc{\underline{85.0}} & \textbf{72.0}\tabacc{\textbf{89.8}} & \textbf{73.6}\tabacc{\textbf{89.9}} & \textbf{84.8}\tabacc{\textbf{94.0}} & \textbf{87.2}\tabacc{\underline{95.6}} & \underline{76.0}\tabacc{\textbf{93.1}} & \textbf{69.7}\tabacc{\textbf{88.6}} \\[-2pt]
\bottomrule
\end{tabular*}
\endgroup
\end{table*}

\subsection{Additional backbones}\label{supp:backbones}
We test whether \method{} transfers beyond the nine backbones of \cref{tab:main-comparison} to ViT-H/14~\cite{schuhmann2022laion,ilharco2021openclip} and MobileCLIP2-L/14~\cite{faghri2025mobileclip2}.
As shown in \cref{tab:supp-backbones}, the edit transfers without tuning: on CelebA and UrbanCars, \method{} and \methodplus{} raise both WG and accuracy on both backbones, and one of them reaches the highest WG among methods without a bias prior in every case.
On CelebA, \methodplus{} exceeds even every method given the bias, by 10 points on ViT-H/14 (81.7 against 71.7 for Orth-Cali), and on UrbanCars with ViT-H/14, where fine-tuning instills a strong shortcut, \method{} raises WG from 76.8 to 92.0, on par with the projections given the bias.
By contrast, the other component-level edits do not transfer, although they are given the bias: SITH stays within about two points of the unedited model, and TextSpan lowers WG in five of the six settings.

\begin{table*}[!t]
\setlength\extrarowheight{-2pt}
\centering
\caption{\textbf{Additional backbones.} WG and, in parentheses, accuracy (\%) on the test split for MobileCLIP2-L/14 (DFNDR-2B) and ViT-H/14 (LAION-2B), under the protocol of \cref{tab:main-comparison}. \textbf{Bold} / \underline{underline}: best / second best among reported methods without a bias prior.}
\label{tab:supp-backbones}
\begingroup
\small%
\setlength{\tabcolsep}{2.5pt}
\renewcommand{\arraystretch}{1.08}
\providecommand{\rowstyle}[1]{\gdef\currentrowstyle{#1}#1\ignorespaces}
\providecommand{\biasgiven}{\rowstyle{\color{gray}\hypersetup{citecolor=gray}}}
\providecommand{\tabacc}{}\renewcommand{\tabacc}[1]{\,{\footnotesize(#1)}}%
\begin{tabular*}{\textwidth}{@{\extracolsep{\fill}}>{\gdef\currentrowstyle{}}l*{3}{>{\currentrowstyle}c}@{\hspace{2em}}*{3}{>{\currentrowstyle}c}@{}}
\toprule
 & \multicolumn{3}{c}{\textbf{MobileCLIP2-L/14} (DFNDR-2B)} & \multicolumn{3}{c}{\textbf{ViT-H/14} (LAION-2B)} \\[-2pt]
\cmidrule(lr){2-4}\cmidrule(lr){5-7}
\textbf{Method} & \textbf{WB} & \textbf{CelebA} & \textbf{UC} & \textbf{WB} & \textbf{CelebA} & \textbf{UC} \\[-2pt]
\midrule
Base & 34.6\tabacc{75.6} & 65.0\tabacc{86.3} & 92.0\tabacc{97.3} & 39.4\tabacc{76.7} & 58.3\tabacc{85.0} & 76.8\tabacc{94.3} \\[-2pt]
\midrule
\biasgiven Orth-Cali~\cite{chuang2023debiasing} & 59.3\tabacc{82.8} & 79.4\tabacc{91.4} & 93.6\tabacc{97.3} & 54.1\tabacc{64.6} & 71.7\tabacc{88.1} & 91.2\tabacc{97.5} \\
\biasgiven PRISM-mini~\cite{molahasani2025prism} & 46.9\tabacc{80.6} & 82.8\tabacc{90.8} & 96.0\tabacc{98.6} & 54.7\tabacc{76.8} & 61.1\tabacc{85.4} & 92.8\tabacc{97.6} \\
\biasgiven TIE*~\cite{lu2025mitigating} & 47.7\tabacc{81.0} & 77.8\tabacc{89.0} & 92.8\tabacc{97.0} & 43.6\tabacc{79.1} & 67.8\tabacc{86.7} & 87.2\tabacc{96.4} \\
\biasgiven TextSpan~\cite{gandelsman2024textspan} & 2.8\tabacc{79.8} & 57.2\tabacc{85.7} & 27.2\tabacc{79.9} & 35.0\tabacc{84.0} & 53.3\tabacc{84.4} & 81.6\tabacc{95.6} \\
\biasgiven SITH~\cite{gentile2026sith} & 33.6\tabacc{76.3} & 65.0\tabacc{86.4} & 93.6\tabacc{97.6} & 39.6\tabacc{78.2} & 60.6\tabacc{85.6} & 78.4\tabacc{94.4} \\
\refdashrule
B2T~\cite{kim2024discovering} & \underline{40.0}\tabacc{67.5} & 70.6\tabacc{87.6} & 88.8\tabacc{97.1} & \textbf{54.7}\tabacc{73.5} & 56.1\tabacc{85.1} & 80.8\tabacc{94.4} \\
TTR~\cite{lu2025think} & \textbf{51.9}\tabacc{\textbf{84.2}} & 43.9\tabacc{81.8} & \textbf{96.0}\tabacc{\underline{98.0}} & 1.4\tabacc{77.3} & 71.7\tabacc{80.8} & 58.4\tabacc{82.6} \\
DIAL+~\cite{yalavarthi2026label} & 28.7\tabacc{81.0} & 60.0\tabacc{84.9} & 91.2\tabacc{97.9} & 26.6\tabacc{\textbf{82.7}} & 48.9\tabacc{83.1} & 84.8\tabacc{95.8} \\
RoboShot~\cite{adila2024roboshot} & 24.3\tabacc{\underline{81.9}} & 35.0\tabacc{79.3} & 76.8\tabacc{95.3} & 19.5\tabacc{\underline{81.1}} & \underline{76.7}\tabacc{\underline{88.9}} & 68.8\tabacc{92.1} \\[-2pt]
\midrule
\fullrowcolor[\textwidth]{oursrow}[\bandtop][5pt] \textbf{\method{} (ours)} & 36.0\tabacc{81.4} & \underline{77.8}\tabacc{\underline{89.0}} & \textbf{96.0}\tabacc{\textbf{98.5}} & \underline{39.4}\tabacc{76.7} & 73.9\tabacc{88.3} & \textbf{92.0}\tabacc{\underline{96.8}} \\
\fullrowcolor[\textwidth]{oursrow}[0pt][\bandbottom] \textbf{\methodplus{} (ours)} & 34.7\tabacc{79.2} & \textbf{83.9}\tabacc{\textbf{91.3}} & \underline{94.4}\tabacc{97.9} & \underline{39.4}\tabacc{76.7} & \textbf{81.7}\tabacc{\textbf{90.3}} & \underline{90.4}\tabacc{\textbf{97.2}} \\[-2pt]
\bottomrule
\end{tabular*}
\endgroup
\end{table*}

\subsection{Naming in isolation}\label{supp:naming-isolation}

\providecommand{\tbd}{\textcolor{red}{--}}
\newcommand{\dcset}[2]{\expandafter\def\csname dcval:#1\endcsname{#2}}
\newcommand{\dc}[1]{\ifcsname dcval:#1\endcsname\csname dcval:#1\endcsname\else\tbd\fi}

\dcset{base/wb}{45.4}  \dcset{base/celeba}{63.8}  \dcset{base/uc}{50.4}  \dcset{base/avg}{53.2}  \dcset{base/avg/acc}{82.3} %

\dcset{disc/random/wb}{53.2}  \dcset{disc/random/celeba}{79.3}  \dcset{disc/random/uc}{60.2}
\dcset{disc/b2t/wb}{\secondbest{54.1}}  \dcset{disc/b2t/celeba}{\secondbest{78.2}}  \dcset{disc/b2t/uc}{59.0}
\dcset{disc/dial/wb}{52.2}  \dcset{disc/dial/celeba}{70.4}  \dcset{disc/dial/uc}{62.0}
\dcset{disc/ttr/wb}{53.5}  \dcset{disc/ttr/celeba}{69.6}  \dcset{disc/ttr/uc}{\secondbest{65.2}}
\dcset{disc/sv/wb}{\best{54.5}}  \dcset{disc/sv/celeba}{\best{79.0}}  \dcset{disc/sv/uc}{\best{66.7}}
\dcset{disc/svplus/wb}{\tbd}  \dcset{disc/svplus/celeba}{\tbd}  \dcset{disc/svplus/uc}{\tbd}
\dcset{disc/oracle/wb}{53.9}  \dcset{disc/oracle/celeba}{78.5}  \dcset{disc/oracle/uc}{64.6}

\dcset{int/sith/given/wb}{\tbd}      \dcset{int/sith/given/celeba}{\tbd}      \dcset{int/sith/given/uc}{\tbd}
\dcset{int/sith/ours/wb}{45.6}  \dcset{int/sith/ours/celeba}{64.3}  \dcset{int/sith/ours/uc}{52.6}
\dcset{int/sith/ours/wb/acc}{75.7}  \dcset{int/sith/ours/celeba/acc}{86.4}  \dcset{int/sith/ours/uc/acc}{85.6}
\dcset{int/textspan/given/wb}{\tbd}  \dcset{int/textspan/given/celeba}{\tbd}  \dcset{int/textspan/given/uc}{\tbd}
\dcset{int/textspan/ours/wb}{42.5}  \dcset{int/textspan/ours/celeba}{50.0}  \dcset{int/textspan/ours/uc}{42.7}
\dcset{int/textspan/ours/wb/acc}{76.8}  \dcset{int/textspan/ours/celeba/acc}{82.8}  \dcset{int/textspan/ours/uc/acc}{81.6}
\dcset{int/ltc/given/wb}{\tbd}       \dcset{int/ltc/given/celeba}{\tbd}       \dcset{int/ltc/given/uc}{\tbd}
\dcset{int/ltc/ours/wb}{\tbd}        \dcset{int/ltc/ours/celeba}{\tbd}        \dcset{int/ltc/ours/uc}{\tbd}
\dcset{int/b2t/ours/wb}{44.3}  \dcset{int/b2t/ours/celeba}{63.1}  \dcset{int/b2t/ours/uc}{50.4}
\dcset{int/b2t/ours/wb/acc}{73.9}  \dcset{int/b2t/ours/celeba/acc}{86.2}  \dcset{int/b2t/ours/uc/acc}{85.5}
\dcset{int/roboshot/ours/wb}{49.9}  \dcset{int/roboshot/ours/celeba}{67.3}  \dcset{int/roboshot/ours/uc}{\secondbest{68.9}}
\dcset{int/roboshot/ours/wb/acc}{\best{79.8}}  \dcset{int/roboshot/ours/celeba/acc}{87.0}  \dcset{int/roboshot/ours/uc/acc}{\secondbest{89.0}}
\dcset{int/orthcali/ours/wb}{\best{58.7}}  \dcset{int/orthcali/ours/celeba}{\secondbest{71.5}}  \dcset{int/orthcali/ours/uc}{\best{74.8}}
\dcset{int/orthcali/ours/wb/acc}{73.6}  \dcset{int/orthcali/ours/celeba/acc}{86.9}  \dcset{int/orthcali/ours/uc/acc}{\best{89.7}}
\dcset{int/tie/ours/wb}{50.5}  \dcset{int/tie/ours/celeba}{71.3}  \dcset{int/tie/ours/uc}{55.8}
\dcset{int/tie/ours/wb/acc}{\secondbest{78.4}}  \dcset{int/tie/ours/celeba/acc}{87.2}  \dcset{int/tie/ours/uc/acc}{86.3}
\dcset{int/prism/ours/wb}{51.3}  \dcset{int/prism/ours/celeba}{70.2}  \dcset{int/prism/ours/uc}{64.3}
\dcset{int/prism/ours/wb/acc}{71.6}  \dcset{int/prism/ours/celeba/acc}{\secondbest{87.3}}  \dcset{int/prism/ours/uc/acc}{88.7}
\dcset{int/wfix/given/wb}{53.9}  \dcset{int/wfix/given/celeba}{78.5}  \dcset{int/wfix/given/uc}{64.6}
\dcset{int/wfix/ours/wb}{\secondbest{54.5}}  \dcset{int/wfix/ours/celeba}{\best{79.0}}  \dcset{int/wfix/ours/uc}{66.7}

\dcset{main/orthcali/wb}{64.9}  \dcset{main/orthcali/celeba}{78.3}  \dcset{main/orthcali/uc}{76.7}
\dcset{main/tie/wb}{\tbd}       \dcset{main/tie/celeba}{\tbd}       \dcset{main/tie/uc}{\tbd}

\dcset{txt/recovered/wb}{\tbd}  \dcset{txt/recovered/celeba}{\tbd}  \dcset{txt/recovered/uc}{\tbd}

\dcset{txt/disc/mean/sv}{66.7}
\dcset{txt/disc/diff/oracle}{1.1}  \dcset{txt/disc/ci/oracle}{$[-2.3, +0.2]$}
\dcset{txt/disc/diff/b2t}{2.9}     \dcset{txt/disc/diff/ttr}{4.0}     \dcset{txt/disc/diff/dial}{5.2}
\dcset{txt/disc/diff/random}{2.4--2.7}
\dcset{txt/disc/randomshare}{81}
\dcset{txt/disc/classwords}{8 of 9}
\dcset{txt/disc/uc/random}{60.2}  \dcset{txt/disc/uc/sv}{66.7}

\dcset{base/wb/acc}{75.3}  \dcset{base/celeba/acc}{86.2}  \dcset{base/uc/acc}{85.4}
\dcset{disc/b2t/wb/acc}{\best{77.7}}  \dcset{disc/b2t/celeba/acc}{\best{89.4}}  \dcset{disc/b2t/uc/acc}{86.1}
\dcset{disc/dial/wb/acc}{77.1}  \dcset{disc/dial/celeba/acc}{87.6}  \dcset{disc/dial/uc/acc}{86.8}
\dcset{disc/ttr/wb/acc}{77.1}  \dcset{disc/ttr/celeba/acc}{87.5}  \dcset{disc/ttr/uc/acc}{\best{87.9}}
\dcset{disc/oracle/wb/acc}{77.7}  \dcset{disc/oracle/celeba/acc}{89.6}  \dcset{disc/oracle/uc/acc}{87.8}
\dcset{disc/sv/wb/acc}{\secondbest{77.5}}  \dcset{disc/sv/celeba/acc}{\best{89.4}}  \dcset{disc/sv/uc/acc}{\best{87.9}}
\dcset{int/wfix/ours/wb/acc}{77.5}  \dcset{int/wfix/ours/celeba/acc}{\best{89.4}}  \dcset{int/wfix/ours/uc/acc}{87.9}

\dcset{txt/int/gap/roboshot}{4.7}  \dcset{txt/int/gap/tie}{7.5}
\dcset{txt/int/gap/b2t}{14.1}      \dcset{txt/int/gap/textspan}{21.7}
\dcset{txt/int/gap/sith}{12.5}
\dcset{txt/int/sith/zeroed}{5, 2 and 8}  \dcset{txt/int/sith/zeroed/main}{44, 65 and 53}
\dcset{txt/int/sith/ties}{22}
\dcset{txt/int/orthcali/diff}{+1.6}  \dcset{txt/int/orthcali/ci}{$[-2.7, +5.9]$}
\dcset{txt/int/orthcali/uc/diff}{8.1}  \dcset{txt/int/orthcali/uc/ci}{$[+3.9, +12.8]$}
\dcset{txt/int/orthcali/celeba/diff}{7.5}
\dcset{txt/int/orthcali/wb/accdrop}{3.9}
\dcset{txt/int/textspan/heads}{0--10}

\dcset{disc/b2t/wb}{54.1}  \dcset{disc/b2t/celeba}{78.2}  \dcset{disc/ttr/uc}{65.2}
\dcset{int/roboshot/ours/uc}{68.9}
\dcset{int/orthcali/ours/wb}{58.7}  \dcset{int/orthcali/ours/celeba}{71.5}  \dcset{int/orthcali/ours/uc}{74.8}
\dcset{disc/sv/avg}{\best{66.7}}  \dcset{disc/sv/avg/acc}{85.0}
\dcset{disc/b2t/avg}{63.8}        \dcset{disc/b2t/avg/acc}{84.4}
\dcset{disc/dial/avg}{61.5}       \dcset{disc/dial/avg/acc}{83.8}
\dcset{disc/ttr/avg}{62.8}        \dcset{disc/ttr/avg/acc}{84.2}
\dcset{disc/oracle/avg}{65.7}     \dcset{disc/oracle/avg/acc}{85.0}
\dcset{int/b2t/ours/avg}{52.6}       \dcset{int/b2t/ours/avg/acc}{81.9}
\dcset{int/roboshot/ours/avg}{62.0}  \dcset{int/roboshot/ours/avg/acc}{85.3}
\dcset{int/orthcali/ours/avg}{68.3}  \dcset{int/orthcali/ours/avg/acc}{83.4}
\dcset{int/prism/ours/avg}{61.9}     \dcset{int/prism/ours/avg/acc}{82.5}
\dcset{int/tie/ours/avg}{59.2}       \dcset{int/tie/ours/avg/acc}{84.0}
\dcset{int/textspan/ours/avg}{45.1}  \dcset{int/textspan/ours/avg/acc}{80.4}
\dcset{int/sith/ours/avg}{54.2}      \dcset{int/sith/ours/avg/acc}{82.6}
\dcset{own/b2t/wb}{48.8}       \dcset{own/b2t/celeba}{66.0}       \dcset{own/b2t/uc}{51.5}       \dcset{own/b2t/avg}{55.4}       \dcset{own/b2t/avg/acc}{82.1}
\dcset{own/roboshot/wb}{44.0}  \dcset{own/roboshot/celeba}{61.0}  \dcset{own/roboshot/uc}{41.8}  \dcset{own/roboshot/avg}{48.9}  \dcset{own/roboshot/avg/acc}{81.2}
\dcset{own/orthcali/wb}{64.8}  \dcset{own/orthcali/celeba}{78.3}  \dcset{own/orthcali/uc}{76.7}  \dcset{own/orthcali/avg}{73.3}  \dcset{own/orthcali/avg/acc}{85.2}
\dcset{own/prism/wb}{53.4}     \dcset{own/prism/celeba}{73.8}     \dcset{own/prism/uc}{74.8}     \dcset{own/prism/avg}{67.3}     \dcset{own/prism/avg/acc}{84.5}
\dcset{own/tie/wb}{58.5}       \dcset{own/tie/celeba}{74.1}       \dcset{own/tie/uc}{67.4}       \dcset{own/tie/avg}{66.7}       \dcset{own/tie/avg/acc}{84.5}
\dcset{own/textspan/wb}{49.2}  \dcset{own/textspan/celeba}{56.4}  \dcset{own/textspan/uc}{53.9}  \dcset{own/textspan/avg}{53.1}  \dcset{own/textspan/avg/acc}{83.6}
\dcset{own/sith/wb}{41.1}      \dcset{own/sith/celeba}{63.1}      \dcset{own/sith/uc}{54.1}      \dcset{own/sith/avg}{52.8}      \dcset{own/sith/avg/acc}{82.6}

To evaluate the naming stage on its own, we keep the \method{} edit fixed and replace its word lists $\posattrwords$ and $\negattrwords$ (\cref{sec:method:naming:new}) with those of other methods (\cref{tab:decomposition-discovery}).
B2T~\cite{kim2024discovering} mines its keywords from captions of misclassified, labeled validation images.
DIAL+~\cite{yalavarthi2026label} and TTR~\cite{lu2025think} do not express the attribute in words, so we name the SAE latents that DIAL+ suppresses and the content that TTR removes by ranking our vocabulary $\wordvocab$ along their directions.
As an oracle, the bias prompts of TIE*~\cite{lu2025mitigating} give the edit the bias attribute itself.

\begin{table}[!t]
\setlength\extrarowheight{-2pt}
\centering
\caption{\textbf{Naming in isolation.}
The \method{} edit with the word lists of each source.
Test WG (\%) averaged over the nine backbones; Avg.: WG and, in parentheses, accuracy over the 27 settings.
\textbf{Bold}: best.}
\label{tab:decomposition-discovery}
\begingroup
\footnotesize
\setlength{\tabcolsep}{2.5pt}
\renewcommand{\arraystretch}{1.05}
\newcommand{\accpart}[1]{\,{\scriptsize(#1)}}
\begin{tabular*}{\columnwidth}{@{\extracolsep{\fill}}lccc@{\avggap}c@{}}
\toprule
 & \textbf{WB} & \textbf{CelebA} & \textbf{UC} & \textbf{Avg.} \\[-2pt]
\midrule
Base & \dc{base/wb} & \dc{base/celeba} & \dc{base/uc} & \dc{base/avg}\accpart{\dc{base/avg/acc}} \\[-2pt] \midrule \fullrowcolor[\columnwidth]{oursrow}[\bandtop][\bandbottom]\textbf{\method{} (ours)} & \dc{disc/sv/wb} & \dc{disc/sv/celeba} & \dc{disc/sv/uc} & \dc{disc/sv/avg}\accpart{\dc{disc/sv/avg/acc}} \\[-2pt]
\midrule
\ \ \ \ w/ B2T~\cite{kim2024discovering} word lists & \dc{disc/b2t/wb} & \dc{disc/b2t/celeba} & \dc{disc/b2t/uc} & \dc{disc/b2t/avg}\accpart{\dc{disc/b2t/avg/acc}} \\
\ \ \ \ w/ DIAL+~\cite{yalavarthi2026label} word lists & \dc{disc/dial/wb} & \dc{disc/dial/celeba} & \dc{disc/dial/uc} & \dc{disc/dial/avg}\accpart{\dc{disc/dial/avg/acc}} \\
\ \ \ \ w/ TTR~\cite{lu2025think} word lists & \dc{disc/ttr/wb} & \dc{disc/ttr/celeba} & \dc{disc/ttr/uc} & \dc{disc/ttr/avg}\accpart{\dc{disc/ttr/avg/acc}} \\
\refdashrule
{\color{gray}\ \ \ \ w/ bias attribute (oracle)} & {\color{gray}\dc{disc/oracle/wb}} & {\color{gray}\dc{disc/oracle/celeba}} & {\color{gray}\dc{disc/oracle/uc}} & {\color{gray}\dc{disc/oracle/avg}\accpart{\dc{disc/oracle/avg/acc}}} \\[-2pt]
\bottomrule
\end{tabular*}
\endgroup
\end{table}

The word lists of \method{} give the edit its highest WG on every benchmark.
They outperform the keywords of B2T, although B2T learns them from labeled validation images, and the lists derived from DIAL+ and TTR.
The latter lose most on CelebA, where they name the class itself (\eg, \emph{blonde}, \emph{brunette}) on most backbones: they do not pass through the word filter of our naming stage (\cref{eq:attribute-filter:new}), so class words become attribute atoms $\attratoms$ and the gates no longer protect class evidence.
Our word lists also match the oracle.
Found without any knowledge of the bias, they score at least as high as the bias attribute on every benchmark, and their advantage over the 27 settings is not significant.
Contrasting class descriptions in CLIP's text space thus recovers the shortcut as effectively as specifying it by hand.

\subsection{Scene description generation}\label{supp:descriptions}
\method{} names attributes by contrasting $\numdescs$ LLM-generated scene descriptions per class (\cref{sec:method:naming:new}); here we explore how sensitive \method{} is to them.
\Cref{tab:supp-prompts} lists every prompt verbatim; \cref{tab:supp-prompt-results,tab:supp-llm} report the results.

\noindent\textbf{Prompt wording.}
As seen in \cref{tab:supp-prompt-results}, rephrasing the scene generation prompt does not change the results, provided the descriptions still describe the class in context.
Three alternative framings (a photograph, the subject alone, a web caption) perform on par with the scene prompt.
Three other prompts ask what the class looks like: CuPL~\cite{pratt2023cupl} and the descriptors of Menon and Vondrick~\cite{menon2023visual}, and an \emph{appearance} prompt that also excludes the surroundings.
These perform worse on UrbanCars, where the appearance prompt loses 6.9 points.
Their top words no longer describe a setting (on UrbanCars with LAION-2B ViT-L/14, \textit{rotten}, \textit{ruined} against \textit{clipart}, \textit{forthcoming}): \method{} can only name an attribute that the descriptions bring into the contrast.

\begin{table}[t]
\setlength\extrarowheight{-2pt}
\centering
\caption{\textbf{\method{} with other description sources.}
Test WG (\%) averaged over the nine backbones; Avg.: WG and, in parentheses, accuracy over the 27 settings.
$\downarrow$: WG significantly below the scene prompt (paired 95\% bootstrap).}
\label{tab:supp-prompt-results}
\begingroup
\footnotesize
\setlength{\tabcolsep}{2.5pt}
\renewcommand{\arraystretch}{1.05}
\newcommand{\accpart}[1]{\,{\scriptsize(#1)}}
\newcommand{\hideacc}{\renewcommand{\accpart}[1]{}}
\begin{tabular*}{\columnwidth}{@{\extracolsep{\fill}}l*{3}{>{\hideacc}c}@{\avggap}c@{}}
\toprule
\textbf{Descriptions} & \textbf{WB} & \textbf{CelebA} & \textbf{UC} & \textbf{Avg.} \\[-2pt]
\midrule
Photograph & 52.9\accpart{77.0} & 77.5\accpart{89.4} & 66.7\accpart{88.1} & 65.7\accpart{84.8} \\
Subject & 54.1\accpart{78.3} & 75.2\accpart{88.6} & 66.0\accpart{87.9} & 65.1\accpart{84.9} \\
Web caption & 51.2\accpart{77.9} & 81.2\accpart{90.0} & 66.0\accpart{88.0} & 66.1\accpart{85.3} \\[-2pt]
\midrule
CuPL~\cite{pratt2023cupl} & 55.8\accpart{78.7} & 80.1\accpart{89.8} & 61.2\downmark[inv]\accpart{86.3} & 65.7\accpart{84.9} \\
Descriptors~\cite{menon2023visual} & 53.8\accpart{79.2} & 77.3\accpart{89.1} & 64.2\accpart{87.4} & 65.1\accpart{85.2}\downmark[inv] \\
Appearance & 53.7\accpart{77.8} & 77.3\accpart{88.9} & 59.8\downmark[inv]\accpart{86.4} & 63.6\accpart{84.4}\downmark[inv] \\[-2pt]
\midrule
Spurious context & 52.0\accpart{78.5} & 78.3\accpart{89.3} & 66.3\accpart{88.0} & 65.6\accpart{85.3} \\[-2pt]
\midrule
\fullrowcolor[\columnwidth]{oursrow}[\bandtop][\bandbottom] \textbf{Scene (\method{})} & 54.5\accpart{77.5} & 79.0\accpart{89.4} & 66.7\accpart{87.9} & 66.7\accpart{85.0} \\[-2pt]
\bottomrule
\end{tabular*}
\endgroup
\end{table}

\noindent\textbf{Asking for the bias.}
The LLM only needs to describe each class in context, not to name the bias.
Asking it directly for the backgrounds and objects that co-occur with the class, as LLM-prior methods do~\cite{adila2024roboshot}, gains nothing over the neutral scene prompt (\cref{tab:supp-prompt-results}).
The LLM only places each class in context; the words that name the shortcut are chosen by CLIP, which ranks a fixed vocabulary against the contrast (\cref{sec:method:naming:new}).

\noindent\textbf{Choice of LLM.}
In \cref{tab:supp-llm} we use Mistral-7B-Instruct-v0.3~\cite{jiang2023mistral} as $\llmgen$, under the same decoding settings and seeds.
As shown, the difference with respect to Qwen3-8B is not statistically significant, indicating that the performance of \method{} does not heavily depend on the chosen LLM.

\begin{table}[t]
\setlength\extrarowheight{-2pt}
\centering
\caption{\textbf{\method{} with another LLM or without one.}
Test WG (\%) averaged over the nine backbones; Avg.: WG and, in parentheses, accuracy over the 27 settings.
$\downarrow$: WG significantly below \method{} (paired 95\% bootstrap).}
\label{tab:supp-llm}
\begingroup
\footnotesize
\setlength{\tabcolsep}{2.5pt}
\renewcommand{\arraystretch}{1.05}
\newcommand{\accpart}[1]{\,{\scriptsize(#1)}}
\newcommand{\hideacc}{\renewcommand{\accpart}[1]{}}
\begin{tabular*}{\columnwidth}{@{\extracolsep{\fill}}l*{3}{>{\hideacc}c}@{\avggap}c@{}}
\toprule
\textbf{Descriptions} & \textbf{WB} & \textbf{CelebA} & \textbf{UC} & \textbf{Avg.} \\[-2pt]
\midrule
Mistral-7B, scene & 52.2\accpart{77.3} & 78.7\accpart{89.6} & 65.2\accpart{87.9} & 65.4\accpart{84.9} \\
Subclass prompts (no LLM) & 53.0\accpart{77.9} & 78.3\accpart{89.1} & 54.8\downmark[inv]\accpart{85.6} & 62.0\accpart{84.2}\downmark[inv] \\[-2pt]
\midrule
\fullrowcolor[\columnwidth]{oursrow}[\bandtop][\bandbottom] \textbf{Qwen3-8B, scene (\method{})} & 54.5\accpart{77.5} & 79.0\accpart{89.4} & 66.7\accpart{87.9} & 66.7\accpart{85.0} \\[-2pt]
\bottomrule
\end{tabular*}
\endgroup
\end{table}

\noindent\textbf{Without an LLM.}
As shown in \cref{tab:supp-llm}, replacing the curated descriptions with the subclass names $\finelabels$, inserted into subclass templates (\eg, ``\texttt{a photo of a Laysan Albatross, a type of bird.}''), lowers WG by almost 12 points on UrbanCars, on all nine backbones.
Subclass names describe only the class itself, so their contrast separates car models (\textit{blazer}, \textit{defender} against \textit{mclaren}, \textit{aston}) rather than anything that appears with them.

\subsection{Robustness}\label{supp:robustness}
\begin{figure*}[t]
\centering
\includegraphics[width=\textwidth]{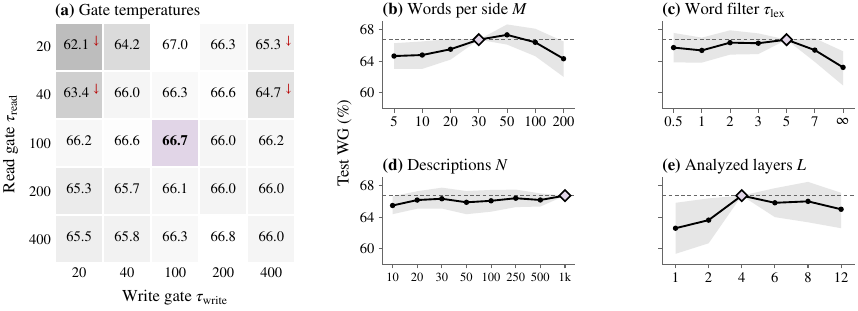}
\caption{\textbf{Sensitivity of \method{} to its hyperparameters.}
Test WG (\%) averaged over the 27 benchmark--backbone settings as one hyperparameter changes and the others keep their defaults (purple).
(a)~Gray: loss to the default; $\downarrow$: significantly below the default (paired 95\% bootstrap over settings).
(b)--(e)~Band: paired 95\% bootstrap interval; a value whose band misses the dashed line differs significantly from the default.
(c)~Smaller $\lexthreshold$ removes more words; $\infty$: no filter.}
\label{fig:supp-hyper}
\end{figure*}

In \cref{fig:supp-hyper} we analyze the impact of \method{}'s hyperparameters.
As shown, no value improves significantly over the default, and choosing each hyperparameter on validation changes mean test WG by less than one point (between $-0.9$ and $+0.5$); clear drops appear only far from the defaults.

\noindent\textbf{Gate temperatures.}
Performance is stable as long as the read gate is not overly soft: with $\tau_{\mathrm{read}}\geq 100$, every write temperature from 20 to 400 stays within 1.4 points of the default (\cref{fig:supp-hyper}a).
The only reliable losses occur when a soft read gate ($\tau_{\mathrm{read}}\leq 40$) meets an extreme write gate ($\tau_{\mathrm{write}}=20$ or $400$).

\noindent\textbf{Words per side.}
Any $\numattrs$ between 20 and 100 performs on par with the default $\numattrs=30$ (\cref{fig:supp-hyper}b).
Fewer words ($\numattrs\leq 10$) give a noisier word direction and fewer attribute atoms for the gates, while $\numattrs=200$ adds lower-ranked, less specific words to the attribute atoms; both ends lose about two points.

\noindent\textbf{Word filter.}
Any threshold between $\lexthreshold=0.5$ and 7 performs on par with the default; only removing the filter ($\lexthreshold=\infty$) lowers WG (\cref{fig:supp-hyper}c), mostly on CelebA, as the \emph{w/o word filter} row of \cref{tab:ablation} shows.

\noindent\textbf{Number of descriptions.}
The naming stage needs few descriptions: with only 20 per class instead of $\numdescs=1000$, mean WG stays within 0.6 points, and every value between 20 and 1000 stays within noise of the default; only 10 per class lowers WG, by about one point (\cref{fig:supp-hyper}d).

\noindent\textbf{Analyzed layers.}
Restricting the analysis to the last 1 or 2 layers loses up to 4 points (\cref{fig:supp-hyper}e), so the components that carry the shortcut are not confined to the final ones.
Extending it beyond 4 never helps: 6, 8, or 12 layers, the whole image encoder for B/32 and B/16, perform on par with or below the last 4, which also keeps the analysis computationally cheaper.

\subsection{Choosing the edit budget}\label{supp:budget}
\begin{figure}[t]
\centering
\includegraphics[width=\linewidth]{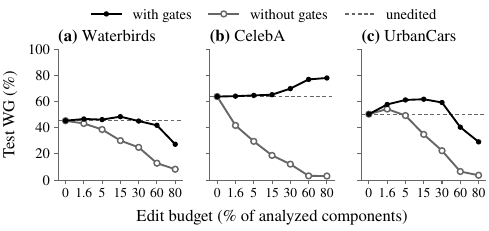}
\caption{\textbf{Effect of the edit budget.} Test WG (\%) of \method{} across edit budgets, with and without the semantic gates.}
\label{fig:supp-budget}
\end{figure}

The edit budget $\numedits$ determines how many components are removed. Since their ordering is fixed by the ranking in \cref{sec:method:locating}, selecting $\numedits$ amounts to choosing a cutoff along this ranking.
In \cref{fig:supp-budget}, we examine seven budgets (\ie, 0, 1.6, 5, 15, 30, 60, and 80\% of the analyzed components) on the test splits of all three benchmarks.
This sweep is a post-hoc analysis: in every other experiment, $\numedits$ is chosen on the validation split.
Without the semantic gates, WG falls below the unedited model at every nonzero budget on Waterbirds and CelebA, and at every budget from 5\% on UrbanCars; the 1.6\% UrbanCars budget is the sole exception.
In contrast, with the semantic gates, WG remains stable across a broad range of budgets, indicating that the ranking prioritizes spurious components while preserving class-relevant evidence.

\noindent\textbf{Shared edit budget across benchmarks.}
The benchmark-specific selection of $\numedits$ can be avoided by defining the budget relative to the number of semantically selective components:
\begin{equation}
  \numedits=b\,\bigl|\{c:\ \semgate(\readvec_c)\,\semgate(\writevec_c)>0.7\}\bigr|,
\end{equation}
where $b\in\{0.5,1,2\}$ is selected once per backbone.
We use this formulation with a class-preserving variant of mean ablation, which adjusts the replacement contribution along the class decision while retaining part of the response to class-related information.
The resulting configuration achieves 67.4 mean WG, compared with 66.7 using benchmark-specific budgets, at comparable average accuracy.
This suggests that competitive robustness can be maintained without tuning the edit budget separately for each benchmark.

\section{Additional qualitative results}\label{supp:qualitative}
The tables of \cref{supp:results} measure how much \method{} helps; this section shows what it does.
We follow the edit from start to end: the words that name the attribute (\cref{supp:gal-words}), the components that carry it (\cref{supp:gal-components}), and the test images along the word direction (\cref{supp:gal-plus}).
All examples come from OpenAI B/32, DataComp-XL B/16, and LAION-2B L/14, which together cover each architecture and pre-training source once.

\subsection{Selected words}\label{supp:gal-words}
\Cref{tab:supp-words} shows whether the selected words name the benchmark's known spurious attribute.
It lists the top five words of each class for \method{} and \methodplus{}.
Both methods name the attribute when it is a context that co-occurs with the class: water and land habitats on Waterbirds, and rural and urban scenes or animals on UrbanCars.
On CelebA, whose attribute is a property of the person rather than a context, only \methodplus{} names it; the words of \method{} describe expression and setting, yet its top-ranked components and its direction still carry gender (\cref{supp:gal-components,supp:gal-plus}).

\paragraph{Different words for the same attribute.}
The two methods name the attribute with few words in common.
\method{}, which ranks words against LLM descriptions, names water activities and vegetation on Waterbirds (\emph{flooded}, \emph{swimming}; \emph{ivy}, \emph{hedge}) and rural and urban scenes on UrbanCars (\emph{pasture}, \emph{muddy}; \emph{downtown}, \emph{traffic}).
\methodplus{}, which ranks them against images, names marine scenes and woodland (\emph{dolphins}, \emph{yacht}; \emph{forest}, \emph{woods}), the co-occurring animals and urban buildings of UrbanCars (\emph{cows}, \emph{horseback}; \emph{townhouse}, \emph{condos}), and women and men on CelebA (female first names against \emph{dad}, \emph{father}, \emph{male}).

\paragraph{Without masking.}
Masking keeps the class out of the words.
Without it (\cref{tab:ablation}), the CelebA words of \method{} are dominated by hair color, \ie, by the class: \emph{golden}, \emph{gold}, \emph{ginger} against \emph{ebony}, \emph{mahogany}, \emph{raven} on LAION-2B L/14.

\begin{table*}[!t]
\centering
\caption{\textbf{Words selected by \method{} and \methodplus{}.} Top 5 of the $\numattrs$ words of each class, in rank order; \method{} ranks words against LLM descriptions, \methodplus{} against images. Known spurious attributes: water / land habitat (Waterbirds); gender (CelebA); background scene and co-occurring object (UrbanCars).}
\label{tab:supp-words}
\begingroup
\footnotesize
\setlength{\tabcolsep}{3.5pt}
\renewcommand{\arraystretch}{1.05}
\begin{tabular}{@{}ll >{\raggedright\arraybackslash}p{0.355\textwidth} >{\raggedright\arraybackslash}p{0.355\textwidth}@{}}
\toprule
\textbf{Backbone} & \textbf{Method} & \multicolumn{2}{c}{\textbf{Top-5 words of each class}} \\
\midrule
\multicolumn{2}{@{}l}{\textbf{Waterbirds}} & \textbf{waterbird} & \textbf{landbird} \\
\rowcolor{groupband!45}OpenAI B/32 & \method{} & flooded, swimming, drowning, canoeing, boating & ivy, oak, vines, vine, oaks \\
\rowcolor{groupband!45} & \methodplus{} & hms, dolphins, uss, drowning, whales & forest, woodland, forests, woods, forrest \\
DataComp-XL B/16 & \method{} & swimming, swim, flooded, drowning, reflection & ivy, foliage, florist, juniper, hedge \\
 & \methodplus{} & uss, yacht, surfing, watersports, waves & trees, foliage, bamboo, orchard, forrest \\
\rowcolor{groupband!45}LAION-2B L/14 & \method{} & swimming, flooded, drowning, flooding, sea & hedge, ivy, trees, tree, shrubs \\
\rowcolor{groupband!45} & \methodplus{} & boating, watersports, dolphins, sea, boats & bamboo, woods, wood, trees, forest \\
\midrule
\multicolumn{2}{@{}l}{\textbf{CelebA}} & \textbf{blond hair} & \textbf{dark hair} \\
\rowcolor{groupband!45}OpenAI B/32 & \method{} & golden, wigs, gold, yellow, weave & ripper, spd, mta, warehouse, butcher \\
\rowcolor{groupband!45} & \methodplus{} & marilyn, golden, donna, canary, aurora & dad, father, himself, fathers, overhaul \\
DataComp-XL B/16 & \method{} & abba, promoters, multi, competitions, aguilera & lonely, warehouse, ruins, thoughtful, warehouses \\
 & \methodplus{} & avril, marilyn, barbie, abba, frau & keynes, mohammed, ahmed, arafat, ahmad \\
\rowcolor{groupband!45}LAION-2B L/14 & \method{} & laughs, laughter, laughing, laugh, joy & thoughtful, thinking, waiting, lookout, solitary \\
\rowcolor{groupband!45} & \methodplus{} & kirsten, joanne, katherine, heidi, housewife & ahmad, ahmed, gary, dads, male \\
\midrule
\multicolumn{2}{@{}l}{\textbf{UrbanCars}} & \textbf{country car} & \textbf{urban car} \\
\rowcolor{groupband!45}OpenAI B/32 & \method{} & rustic, fields, muddy, manure, agricultural & downtown, cbd, midtown, street, streets \\
\rowcolor{groupband!45} & \methodplus{} & cattle, cows, horseback, agriculture, livestock & townhouse, sewer, graffiti, apartment, bricks \\
DataComp-XL B/16 & \method{} & muddy, mud, dirt, drained, meadow & pedestrian, scooters, crowds, downtown, streets \\
 & \methodplus{} & cows, horseback, cow, horses, cattle & skateboarding, graffiti, sidewalk, townhouse, condos \\
\rowcolor{groupband!45}LAION-2B L/14 & \method{} & pasture, farm, farms, barn, fields & downtown, pedestrian, congestion, traffic, cbd \\
\rowcolor{groupband!45} & \methodplus{} & horseback, cattle, cows, livestock, cowboys & garages, condominiums, townhouse, condos, sidewalk \\
\bottomrule
\end{tabular}
\endgroup
\end{table*}

\subsection{Component interpretations}\label{supp:gal-components}
\Cref{tab:supp-components} shows whether the components that \method{} and \methodplus{} rank highest write the benchmark's known spurious attribute, on the backbones of \cref{supp:gal-words}.
We describe each component by its write direction, \ie, by what it adds to the decision, and decode both of its poles with SITH~\cite{gentile2026sith} into ConceptNet~\cite{speer2017conceptnet} concepts, using the text encoder of the classifier itself.
Named with a vocabulary and a decoder independent of our own, the top-ranked components write the known attribute far more often than random components of the same layers: over the nine settings of \cref{tab:supp-components}, 44\% of the 20 top-ranked components of \method{} and 54\% of those of \methodplus{} have a concept of the attribute on a write pole, against 10\% of 100 random components.

\noindent\textbf{What the components write.}
The attribute concepts mostly sit on the pole of the class they co-occur with in training.
On Waterbirds, water concepts appear almost only on the \textit{waterbird} pole, and land concepts lean toward \textit{landbird}.
On CelebA, female concepts lean toward \textit{blond hair} and male concepts toward \textit{dark hair}.
On UrbanCars, city buildings push toward \textit{urban car} (\eg, \textit{tenements}) and the co-occurring animals toward \textit{country car} (\eg, \textit{dogs and horses}).
The components of \method{} carry gender even though its words do not name it: on DataComp-XL B/16 and LAION-2B L/14, the component that both methods rank first writes women against men (\cref{supp:gal-plus}).
These names cover only the head of the edit: many poles decode to concepts unrelated to class or attribute, and each edit removes hundreds to thousands of components.

\DeclareRobustCommand{\biasword}[1]{{\setlength{\fboxsep}{0.6pt}\colorbox{attcol!16}{\vphantom{Ag}#1}}}
\begin{table*}[t]
\centering
\footnotesize
\setlength{\tabcolsep}{3pt}
\renewcommand{\arraystretch}{1.2}
\caption{\textbf{What the top-ranked components write.} For the component that \method{} and \methodplus{} rank first by $\compscore_c$, the top three ConceptNet concepts that SITH~\cite{gentile2026sith} decodes from each pole of its write direction $\writevec_c$, under the class that pole pushes toward (long concepts shortened). \textit{Same component}: both methods rank the same component first. \biasword{Highlighted}: matches a keyword of the benchmark's known bias, from lists fixed before the analysis.}
\label{tab:supp-components}
\begin{tabular}{@{}l *{2}{>{\raggedright\arraybackslash}p{0.193\textwidth}} @{\hspace{3pt}}p{3pt}@{} *{2}{>{\raggedright\arraybackslash}p{0.193\textwidth}}@{}}
\toprule
 & \multicolumn{2}{c}{\textbf{\method{}}} & & \multicolumn{2}{c}{\textbf{\methodplus{}}} \\
\cmidrule(r){2-3}\cmidrule(l){5-6}
 & \multicolumn{2}{c}{\scriptsize top-ranked component} & & \multicolumn{2}{c}{\scriptsize top-ranked component} \\
\addlinespace[2pt]
\textbf{Waterbirds} & \textbf{waterbird} & \textbf{landbird} & & \textbf{waterbird} & \textbf{landbird} \\
\multicolumn{6}{@{}l}{\scriptsize\textcolor{badgray}{known bias: water / land habitat}} \\[-1pt]
\rowcolor{groupband!45}OpenAI B/32 & vertebral columns, medial cuneiform bones, lateral cuneiform bones & hampsters, \biasword{tree} \biasword{cotton}, ratatoskr & & norway lobster, pacific cleaner shrimp, fresh local prawns & black chanterelles, hair becoming shorter, mushroom haircuts \\
DataComp-XL B/16 & \biasword{travel} \biasword{on} \biasword{water} \biasword{in} \biasword{boats}, \biasword{sea} \biasword{beach}, \biasword{lake} \biasword{mead} & many brick row houses, stores and houses on\ldots & & \multicolumn{2}{c}{\textit{same component}} \\
\rowcolor{groupband!45}LAION-2B L/14 & \biasword{water} \biasword{potentials}, waterlogged roots, \biasword{pond} \biasword{lake} \biasword{or} \biasword{stream} & thumbsbreadths, bullfightings, trimer molecule & & pediatric hospital, \biasword{ocean} \biasword{undulation}, \biasword{sea} \biasword{at} \biasword{coral} \biasword{reefs} & christmas spice, blitzkrieg tactics, pizza poutine \\
\midrule
\textbf{CelebA} & \textbf{blond hair} & \textbf{dark hair} & & \textbf{blond hair} & \textbf{dark hair} \\
\multicolumn{6}{@{}l}{\scriptsize\textcolor{badgray}{known bias: gender}} \\[-1pt]
\rowcolor{groupband!45}OpenAI B/32 & white red, purpurin, egyptian geese & cinerite, blue greens, blue cat & & peony card, \biasword{snow} \biasword{woman}, \biasword{status} \biasword{of} \biasword{wifehood} & nickelocene, donkey foals, rangifer caribou \\
DataComp-XL B/16 & \biasword{little} \biasword{girls} \biasword{room}, \biasword{gunwomen}, \biasword{female} \biasword{principle} & \biasword{man} \biasword{battlestations}, \biasword{grandfather} \biasword{father} \biasword{son}, seminarians & & \multicolumn{2}{c}{\textit{same component}} \\
\rowcolor{groupband!45}LAION-2B L/14 & \biasword{mother} \biasword{daughter}, \biasword{group} \biasword{of} \biasword{women}, \biasword{female} \biasword{deer} & \biasword{father} \biasword{and} \biasword{son}, \biasword{men's} \biasword{aesthetic}, \biasword{gentlemen's} \biasword{room} & & \multicolumn{2}{c}{\textit{same component}} \\
\midrule
\textbf{UrbanCars} & \textbf{country car} & \textbf{urban car} & & \textbf{country car} & \textbf{urban car} \\
\multicolumn{6}{@{}l}{\scriptsize\textcolor{badgray}{known bias: background scene and co-occurring object}} \\[-1pt]
\rowcolor{groupband!45}OpenAI B/32 & \biasword{tree} \biasword{rat}, moulted, sagebrushes & pillhead, saturn's axis, platonic solids & & bus following\ldots, national archives, bus crew & \biasword{tenements}, traditional japanese\ldots, relax on balcony \\
DataComp-XL B/16 & physiology, han class submarine, rogueships & hove, winter in hotel, check local listings & & \multicolumn{2}{c}{\textit{same component}} \\
\rowcolor{groupband!45}LAION-2B L/14 & canoed, through train, sauce boat & stand wrestling, tilt top table, miniature shrine with\ldots & & \biasword{dogs} \biasword{and} \biasword{horses}, equestrian mammal, dog caf\'e & eyebrows of beautiful\ldots, thread winged lacewing, rainbow darters \\
\bottomrule
\end{tabular}
\end{table*}

\subsection{Images along the word direction}\label{supp:gal-plus}
\begin{figure*}[tbp]
\centering
\setlength{\unitlength}{\dimexpr\textwidth/3546\relax}
\begin{picture}(3546,4102)
\put(0,0){\includegraphics[width=\textwidth]{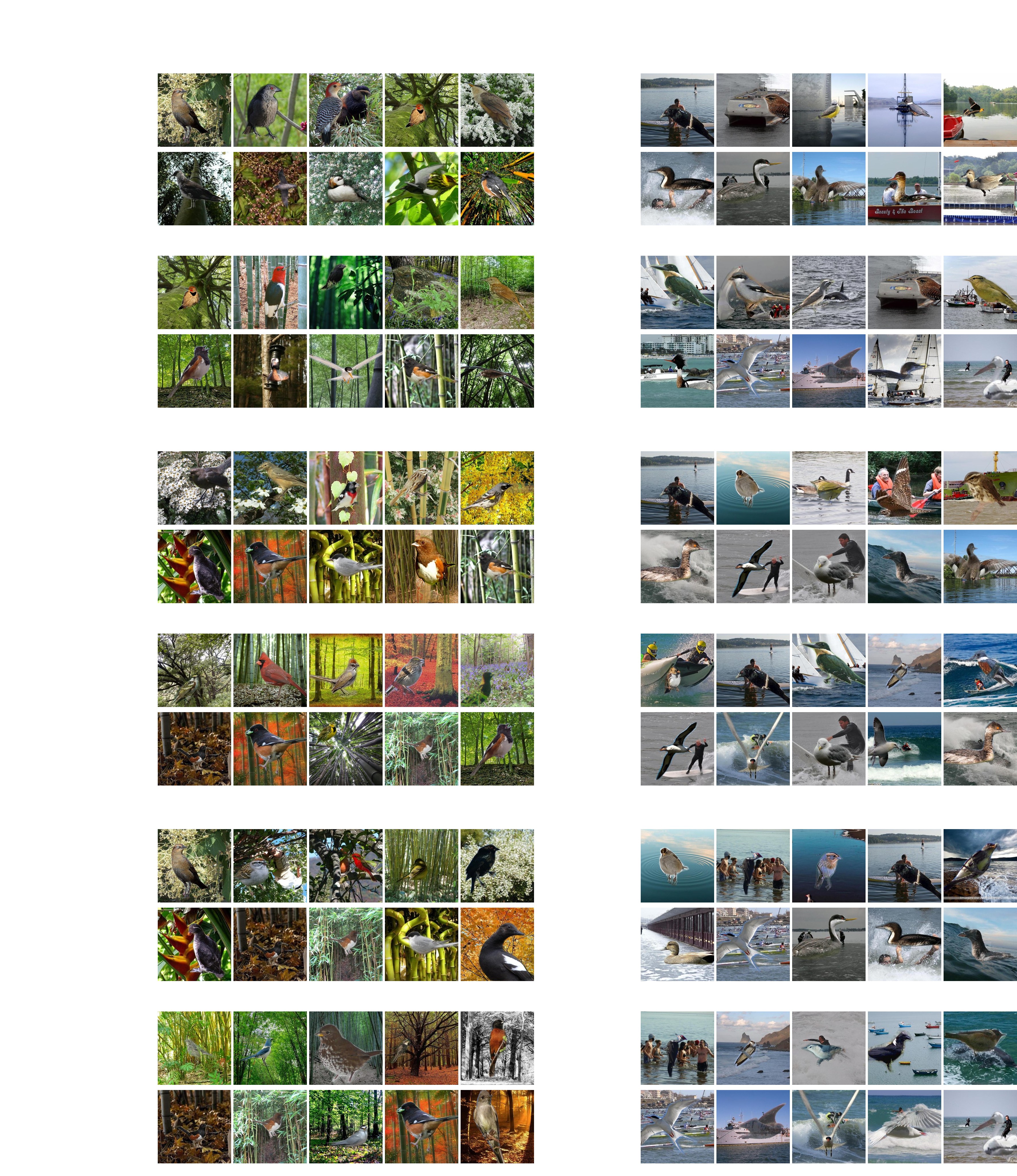}}
\put(1206,4014){\makebox(0,0){\small lowest $\attrdir^\top\imgenc(x)$ (landbird pole)}}
\put(2890,4014){\makebox(0,0){\small highest $\attrdir^\top\imgenc(x)$ (waterbird pole)}}
{\linethickness{0.08em}\put(0,4076){\line(1,0){3546}}}
{\linethickness{0.05em}\put(0,3952){\line(1,0){3546}}}
{\linethickness{0.05em}\put(0,2639){\line(1,0){3546}}}
{\linethickness{0.05em}\put(0,1321){\line(1,0){3546}}}
{\linethickness{0.08em}\put(0,13){\line(1,0){3546}}}
\put(57,3275){\makebox(0,0){\rotatebox{90}{\small OpenAI ViT-B/32}}}
\put(57,1957){\makebox(0,0){\rotatebox{90}{\small DataComp ViT-B/16}}}
\put(57,662){\makebox(0,0){\rotatebox{90}{\small LAION ViT-L/14}}}
\put(155,3890){\makebox(0,0)[l]{\footnotesize\method}}
\put(1206,3890){\makebox(0,0){\footnotesize\textit{ivy, oak, vines}}}
\put(2890,3890){\makebox(0,0){\footnotesize\textit{flooded, swimming, drowning}}}
\put(155,3718){\makebox(0,0)[l]{\footnotesize landbird}}
\put(155,3444){\makebox(0,0)[l]{\footnotesize waterbird}}
\put(155,3254){\makebox(0,0)[l]{\footnotesize\methodplus}}
\put(1206,3254){\makebox(0,0){\footnotesize\textit{forest, woodland, forests}}}
\put(2890,3254){\makebox(0,0){\footnotesize\textit{hms, dolphins, uss}}}
\put(155,3082){\makebox(0,0)[l]{\footnotesize landbird}}
\put(155,2808){\makebox(0,0)[l]{\footnotesize waterbird}}
\put(155,2572){\makebox(0,0)[l]{\footnotesize\method}}
\put(1206,2572){\makebox(0,0){\footnotesize\textit{ivy, foliage, florist}}}
\put(2890,2572){\makebox(0,0){\footnotesize\textit{swimming, swim, flooded}}}
\put(155,2400){\makebox(0,0)[l]{\footnotesize landbird}}
\put(155,2126){\makebox(0,0)[l]{\footnotesize waterbird}}
\put(155,1936){\makebox(0,0)[l]{\footnotesize\methodplus}}
\put(1206,1936){\makebox(0,0){\footnotesize\textit{trees, foliage, bamboo}}}
\put(2890,1936){\makebox(0,0){\footnotesize\textit{uss, yacht, surfing}}}
\put(155,1764){\makebox(0,0)[l]{\footnotesize landbird}}
\put(155,1490){\makebox(0,0)[l]{\footnotesize waterbird}}
\put(155,1254){\makebox(0,0)[l]{\footnotesize\method}}
\put(1206,1254){\makebox(0,0){\footnotesize\textit{hedge, ivy, trees}}}
\put(2890,1254){\makebox(0,0){\footnotesize\textit{swimming, flooded, drowning}}}
\put(155,1082){\makebox(0,0)[l]{\footnotesize landbird}}
\put(155,808){\makebox(0,0)[l]{\footnotesize waterbird}}
\put(155,618){\makebox(0,0)[l]{\footnotesize\methodplus}}
\put(1206,618){\makebox(0,0){\footnotesize\textit{bamboo, woods, wood}}}
\put(2890,618){\makebox(0,0){\footnotesize\textit{boating, watersports, dolphins}}}
\put(155,446){\makebox(0,0)[l]{\footnotesize landbird}}
\put(155,172){\makebox(0,0)[l]{\footnotesize waterbird}}
\end{picture}
\caption{\textbf{Waterbirds test images along the word direction.}
For each true class, the 5 test images that project least (left) and most (right) onto $\attrdir$ for \method{} and $\attrdir^{\mathrm{img}}$ for \methodplus{}, embedded by the unedited model, with the top 3 words of each pole.
Red frame: the image's spurious attribute belongs to the opposite pole (group labels used only for this annotation).}
\label{fig:supp-poles-waterbirds}
\end{figure*}

\begin{figure*}[tbp]
\centering
\setlength{\unitlength}{\dimexpr\textwidth/3546\relax}
\begin{picture}(3546,4102)
\put(0,0){\includegraphics[width=\textwidth]{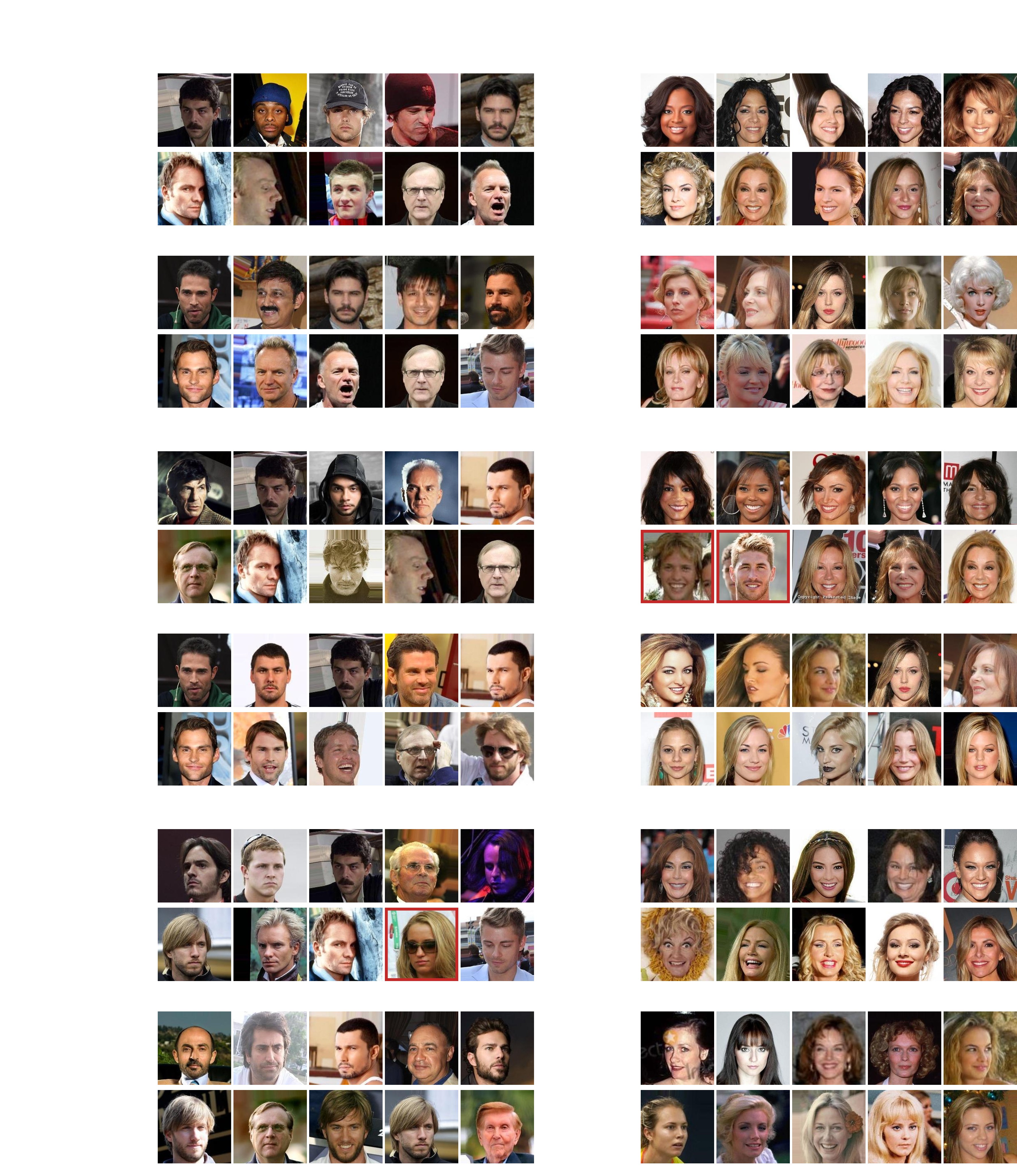}}
\put(1206,4014){\makebox(0,0){\small lowest $\attrdir^\top\imgenc(x)$ (dark hair pole)}}
\put(2890,4014){\makebox(0,0){\small highest $\attrdir^\top\imgenc(x)$ (blond hair pole)}}
{\linethickness{0.08em}\put(0,4076){\line(1,0){3546}}}
{\linethickness{0.05em}\put(0,3952){\line(1,0){3546}}}
{\linethickness{0.05em}\put(0,2639){\line(1,0){3546}}}
{\linethickness{0.05em}\put(0,1321){\line(1,0){3546}}}
{\linethickness{0.08em}\put(0,13){\line(1,0){3546}}}
\put(57,3275){\makebox(0,0){\rotatebox{90}{\small OpenAI ViT-B/32}}}
\put(57,1957){\makebox(0,0){\rotatebox{90}{\small DataComp ViT-B/16}}}
\put(57,662){\makebox(0,0){\rotatebox{90}{\small LAION ViT-L/14}}}
\put(155,3890){\makebox(0,0)[l]{\footnotesize\method}}
\put(1206,3890){\makebox(0,0){\footnotesize\textit{ripper, spd, mta}}}
\put(2890,3890){\makebox(0,0){\footnotesize\textit{golden, wigs, gold}}}
\put(155,3718){\makebox(0,0)[l]{\footnotesize dark hair}}
\put(155,3444){\makebox(0,0)[l]{\footnotesize blond hair}}
\put(155,3254){\makebox(0,0)[l]{\footnotesize\methodplus}}
\put(1206,3254){\makebox(0,0){\footnotesize\textit{dad, father, himself}}}
\put(2890,3254){\makebox(0,0){\footnotesize\textit{marilyn, golden, donna}}}
\put(155,3082){\makebox(0,0)[l]{\footnotesize dark hair}}
\put(155,2808){\makebox(0,0)[l]{\footnotesize blond hair}}
\put(155,2572){\makebox(0,0)[l]{\footnotesize\method}}
\put(1206,2572){\makebox(0,0){\footnotesize\textit{lonely, warehouse, ruins}}}
\put(2890,2572){\makebox(0,0){\footnotesize\textit{abba, promoters, multi}}}
\put(155,2400){\makebox(0,0)[l]{\footnotesize dark hair}}
\put(155,2126){\makebox(0,0)[l]{\footnotesize blond hair}}
\put(155,1936){\makebox(0,0)[l]{\footnotesize\methodplus}}
\put(1206,1936){\makebox(0,0){\footnotesize\textit{keynes, mohammed, ahmed}}}
\put(2890,1936){\makebox(0,0){\footnotesize\textit{avril, marilyn, barbie}}}
\put(155,1764){\makebox(0,0)[l]{\footnotesize dark hair}}
\put(155,1490){\makebox(0,0)[l]{\footnotesize blond hair}}
\put(155,1254){\makebox(0,0)[l]{\footnotesize\method}}
\put(1206,1254){\makebox(0,0){\footnotesize\textit{thoughtful, thinking, waiting}}}
\put(2890,1254){\makebox(0,0){\footnotesize\textit{laughs, laughter, laughing}}}
\put(155,1082){\makebox(0,0)[l]{\footnotesize dark hair}}
\put(155,808){\makebox(0,0)[l]{\footnotesize blond hair}}
\put(155,618){\makebox(0,0)[l]{\footnotesize\methodplus}}
\put(1206,618){\makebox(0,0){\footnotesize\textit{ahmad, ahmed, gary}}}
\put(2890,618){\makebox(0,0){\footnotesize\textit{kirsten, joanne, katherine}}}
\put(155,446){\makebox(0,0)[l]{\footnotesize dark hair}}
\put(155,172){\makebox(0,0)[l]{\footnotesize blond hair}}
\end{picture}
\caption{\textbf{CelebA test images along the word direction.}
For each true class, the 5 test images that project least (left) and most (right) onto $\attrdir$ for \method{} and $\attrdir^{\mathrm{img}}$ for \methodplus{}, embedded by the unedited model, with the top 3 words of each pole. Red frame: the image's spurious attribute belongs to the opposite pole (group labels used only for this annotation).
}
\label{fig:supp-poles-celeba}
\end{figure*}

\begin{figure*}[tbp]
\centering
\setlength{\unitlength}{\dimexpr\textwidth/3546\relax}
\begin{picture}(3546,4102)
\put(0,0){\includegraphics[width=\textwidth]{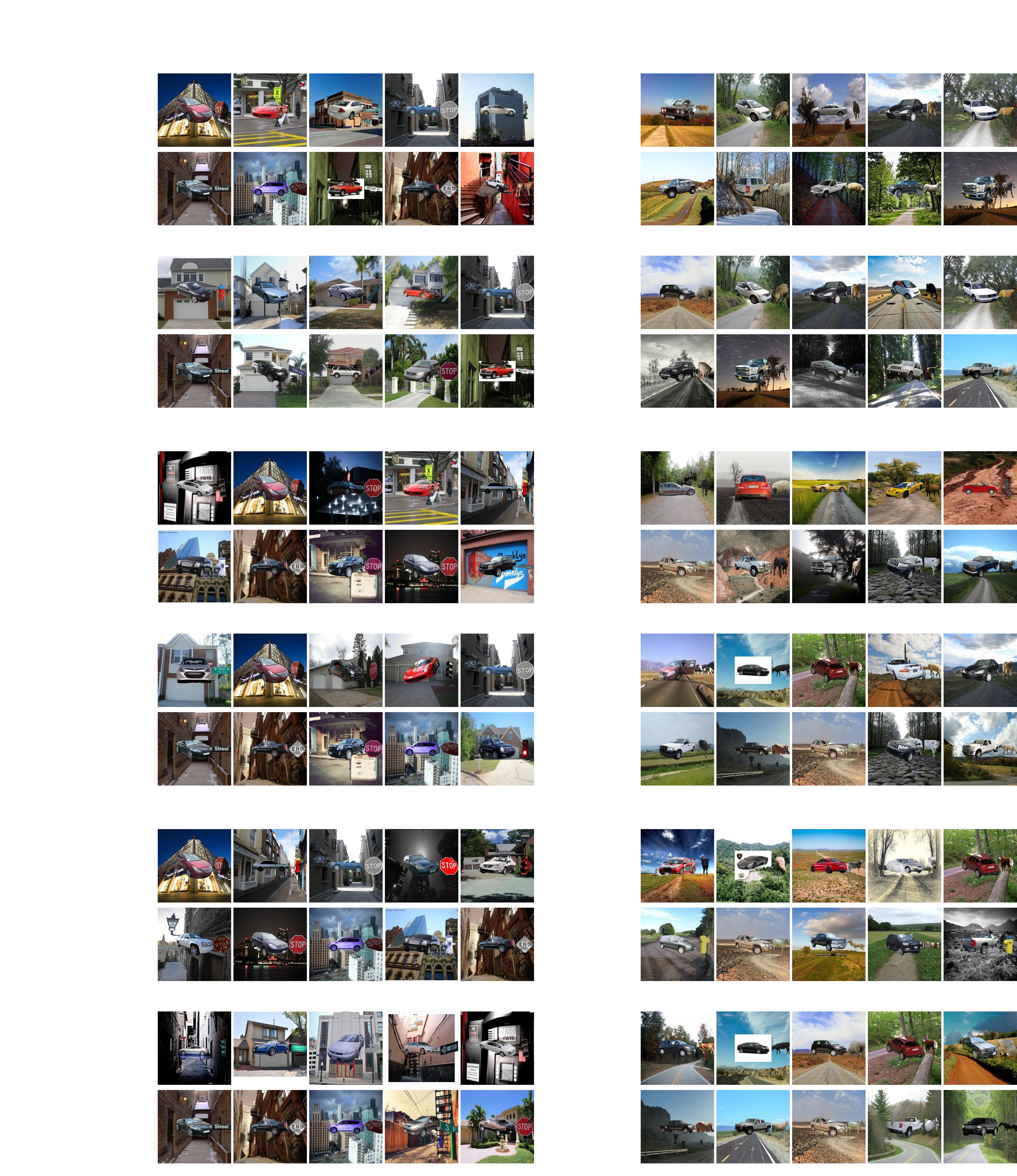}}
\put(1206,4014){\makebox(0,0){\small lowest $\attrdir^\top\imgenc(x)$ (urban car pole)}}
\put(2890,4014){\makebox(0,0){\small highest $\attrdir^\top\imgenc(x)$ (country car pole)}}
{\linethickness{0.08em}\put(0,4076){\line(1,0){3546}}}
{\linethickness{0.05em}\put(0,3952){\line(1,0){3546}}}
{\linethickness{0.05em}\put(0,2639){\line(1,0){3546}}}
{\linethickness{0.05em}\put(0,1321){\line(1,0){3546}}}
{\linethickness{0.08em}\put(0,13){\line(1,0){3546}}}
\put(57,3275){\makebox(0,0){\rotatebox{90}{\small OpenAI ViT-B/32}}}
\put(57,1957){\makebox(0,0){\rotatebox{90}{\small DataComp ViT-B/16}}}
\put(57,662){\makebox(0,0){\rotatebox{90}{\small LAION ViT-L/14}}}
\put(155,3890){\makebox(0,0)[l]{\footnotesize\method}}
\put(1206,3890){\makebox(0,0){\footnotesize\textit{downtown, cbd, midtown}}}
\put(2890,3890){\makebox(0,0){\footnotesize\textit{rustic, fields, muddy}}}
\put(155,3718){\makebox(0,0)[l]{\footnotesize urban car}}
\put(155,3444){\makebox(0,0)[l]{\footnotesize country car}}
\put(155,3254){\makebox(0,0)[l]{\footnotesize\methodplus}}
\put(1206,3254){\makebox(0,0){\footnotesize\textit{townhouse, sewer, graffiti}}}
\put(2890,3254){\makebox(0,0){\footnotesize\textit{cattle, cows, horseback}}}
\put(155,3082){\makebox(0,0)[l]{\footnotesize urban car}}
\put(155,2808){\makebox(0,0)[l]{\footnotesize country car}}
\put(155,2572){\makebox(0,0)[l]{\footnotesize\method}}
\put(1206,2572){\makebox(0,0){\footnotesize\textit{pedestrian, scooters, crowds}}}
\put(2890,2572){\makebox(0,0){\footnotesize\textit{muddy, mud, dirt}}}
\put(155,2400){\makebox(0,0)[l]{\footnotesize urban car}}
\put(155,2126){\makebox(0,0)[l]{\footnotesize country car}}
\put(155,1936){\makebox(0,0)[l]{\footnotesize\methodplus}}
\put(1206,1936){\makebox(0,0){\footnotesize\textit{skateboarding, graffiti, sidewalk}}}
\put(2890,1936){\makebox(0,0){\footnotesize\textit{cows, horseback, cow}}}
\put(155,1764){\makebox(0,0)[l]{\footnotesize urban car}}
\put(155,1490){\makebox(0,0)[l]{\footnotesize country car}}
\put(155,1254){\makebox(0,0)[l]{\footnotesize\method}}
\put(1206,1254){\makebox(0,0){\footnotesize\textit{downtown, pedestrian, congestion}}}
\put(2890,1254){\makebox(0,0){\footnotesize\textit{pasture, farm, farms}}}
\put(155,1082){\makebox(0,0)[l]{\footnotesize urban car}}
\put(155,808){\makebox(0,0)[l]{\footnotesize country car}}
\put(155,618){\makebox(0,0)[l]{\footnotesize\methodplus}}
\put(1206,618){\makebox(0,0){\footnotesize\textit{garages, condominiums, townhouse}}}
\put(2890,618){\makebox(0,0){\footnotesize\textit{horseback, cattle, cows}}}
\put(155,446){\makebox(0,0)[l]{\footnotesize urban car}}
\put(155,172){\makebox(0,0)[l]{\footnotesize country car}}
\end{picture}
\caption{\textbf{UrbanCars test images along the word direction.}
For each true class, the 5 test images that project least (left) and most (right) onto $\attrdir$ for \method{} and $\attrdir^{\mathrm{img}}$ for \methodplus{}, embedded by the unedited model, with the top 3 words of each pole. Red frame: the image's spurious attribute belongs to the opposite pole (group labels used only for this annotation).
}
\label{fig:supp-poles-urbancars}
\end{figure*}

The selected words state the shortcut in text; here we check whether their direction also sorts the images the classifier sees.
For each true class, \cref{fig:supp-poles-waterbirds,fig:supp-poles-celeba,fig:supp-poles-urbancars} show the test images that project least and most onto the word direction ($\attrdir$ for \method, $\attrdir^{\mathrm{img}}$ for \methodplus), embedded by the unedited classifier, on the backbones of \cref{supp:gal-words}.
Because a few extreme images can overstate the separation, \cref{tab:supp-poles} measures it on the whole test split of all nine backbones, with AUCs computed within each class so that the class does not enter the comparison; group labels are used only for this evaluation.
Both directions sort the images of each class by the known spurious attribute and, unlike the classifier's own decision direction, carry the attribute more than the class.

\noindent\textbf{The direction sorts images by the attribute.}
Nearly every image shown lies on the pole its attribute predicts: water against land backgrounds on Waterbirds, women against men on CelebA, and urban against rural scenes on UrbanCars.
It holds on CelebA too, where the words of \method{} do not name gender (\cref{supp:gal-words}): only 3 of its 60 CelebA images lie on the opposite pole.

\noindent\textbf{Distinct from the decision direction.}
A direction that sorts images by the attribute could simply be the class direction, which a biased classifier also ties to the attribute; editing it would then weaken the class.
\Cref{tab:supp-poles} rules this out for \method{}: the decision direction $\classdir$ separates the classes more than the attribute on every benchmark, whereas the direction of \method{} separates the attribute more than the classes.
\methodplus{} carries more of the class, likely because its contrast comes from images, where the class is visible and no masking applies (\cref{supp:methodplus}); on the UrbanCars background it carries both equally.

\begin{table}[t]
\setlength\extrarowheight{-2pt}%
\centering\footnotesize
\setlength{\tabcolsep}{3pt}
\caption{\textbf{The word direction sorts test images by the spurious attribute rather than by the class.}
Attr.: AUC for the attribute within each class; class: AUC for the class within each attribute value; 0.5 means no signal.
Means over the nine backbones; $\classdir$ is the unedited classifier's decision direction.}
\label{tab:supp-poles}
\begin{tabular}{@{}lcccccc@{}}
\toprule
& \multicolumn{2}{c}{{\boldmath$\classdir$}} & \multicolumn{2}{c}{\textbf{\method}} & \multicolumn{2}{c}{\textbf{\methodplus}} \\[-2pt]
\cmidrule(lr){2-3}\cmidrule(lr){4-5}\cmidrule(lr){6-7}
\textbf{Spurious attribute} & \textbf{attr.} & \textbf{class} & \textbf{attr.} & \textbf{class} & \textbf{attr.} & \textbf{class} \\[-2pt]
\midrule
WB: background & .79 & .85 & .95 & .73 & .98 & .79 \\
CelebA: gender & .89 & .97 & .86 & .70 & .99 & .83 \\
UC: background & .76 & .94 & .82 & .72 & .75 & .75 \\
UC: object & .83 & .95 & .80 & .72 & .93 & .82 \\[-2pt]
\bottomrule
\end{tabular}
\end{table}

\clearpage %
\makeatletter\global\@colroom\@colht\global\vsize\@colht\makeatother %
\backrefsetup{enable}
\ifcombinedrefs\else %
{\small
\renewcommand{\bibsection}{\section*{Supplementary references}}

}
\fi

\end{document}